%% file: main.tex
\documentclass[letterpaper]{article}
\usepackage{fix-cm}
\usepackage{aeroeva,times}
\usepackage{amsmath,amsfonts,bm,amssymb}
\usepackage{url}
\usepackage[table]{xcolor}
\usepackage{needspace,booktabs,tabularx,multirow,graphicx,wrapfig}
\usepackage[hidelinks]{hyperref}

\title{AeroEVA: Unified World Modeling\\
and VLM Policy Learning\\
for Embodied Aerial Search}
\author{Tianyi Gao\textsuperscript{1} \quad Danielle Beaulieu\textsuperscript{1} \quad
Chih-Chuan Hsu\textsuperscript{1} \quad Brian Wei\textsuperscript{1}\\
\bfseries Xiaohan Zhang\textsuperscript{2} \quad Srikumar Sastry\textsuperscript{1} \quad
Nathan Jacobs\textsuperscript{1}\\[3pt]
\textsuperscript{1}\,Washington University in St. Louis \qquad
\textsuperscript{2}\,Purdue University}
\hypersetup{pdftitle={AeroEVA: Unified World Modeling and VLM Policy Learning for Embodied Aerial Search},
  pdfauthor={Tianyi Gao, Danielle Beaulieu, Chih-Chuan Hsu, Brian Wei, Xiaohan Zhang, Srikumar Sastry, Nathan Jacobs},
  bookmarksnumbered=true}

\begin{document}
\maketitle
\suppressfloats[t]

\begingroup
\setlength{\textfloatsep}{10pt plus 2pt minus 2pt}
\setlength{\floatsep}{8pt plus 2pt minus 2pt}
\setlength{\intextsep}{8pt plus 2pt minus 2pt}
\setlength{\abovecaptionskip}{3pt}
\setlength{\parskip}{3pt}
\makeatletter
\def\section{\@startsection{section}{1}{\z@}{-1.5ex plus -.3ex minus -.2ex}{1ex plus .2ex}{\large\sc\raggedright}}
\def\subsection{\@startsection{subsection}{2}{\z@}{-1.2ex plus -.3ex minus -.2ex}{.6ex plus .2ex}{\normalsize\sc\raggedright}}
\def\paragraph{\@startsection{paragraph}{4}{\z@}{1ex plus .3ex minus .2ex}{-1em}{\normalsize\bf}}
\let\aeroMainMakeCaption\@makecaption
\long\def\@makecaption#1#2{\begingroup\small\aeroMainMakeCaption{#1}{#2}\endgroup}
\makeatother

\begin{abstract}
\input{sections/abstract}
\end{abstract}

\input{figures/aerotask_teaser}

\input{sections/introduction}
\input{sections/related_work}
\input{sections/problem_formulation}

\input{sections/method}

\input{sections/experiments}

\input{sections/conclusion}

\par
\endgroup

\input{sections/ai_use_statement}

\subsection*{Acknowledgements}

This research used the TGI RAILS advanced compute and data resource which is
supported by the National Science Foundation (award OAC-2232860) and the
Taylor Geospatial Institute.

\bibliography{references}
\bibliographystyle{iclr2027_conference}

\clearpage
\appendix
\input{sections/appendix_results}
\clearpage
\begingroup
\setlength{\parskip}{3pt}
\input{sections/appendix_method}
\par
\endgroup
\end{document}

%% file: sections/abstract.tex
Efficient aerial search for human-specified goals requires anticipating what each move will reveal. Content next to the current view is often predictable even when distant regions are not, yet existing agents remain limited in turning such local foresight into better actions. We introduce \textbf{AeroEVA} (\emph{Envision, Verify, and Act}), a vision-language model (VLM) agent that uses transition prediction in two roles: as a training signal, and as evidence checked before each move. To \emph{envision}, its vision tower learns to predict features of the nearest patches in the neighboring region under each action, and textual transition targets supervise the decoder alongside actions. To \emph{verify}, AeroEVA reuses this predictor to score each candidate move against an aerial-image goal. To \emph{act}, the policy judges when these one-step scores are relevant and combines them with observations and history. Imitation learning alone surpasses prior search agents, and multi-turn reinforcement learning widens the margin to nearly 20 points in success rate. Without retraining, AeroEVA also leads prior methods in unseen regions, with ground-photo and text goals, under disaster-induced appearance change, and on finer grids. We further introduce AeroTask, 696 search tasks across 13 application scenarios whose language goals state task requirements rather than target appearance. Code, model weights, and the dataset are released at {\urlstyle{same}\url{https://humblegamer.github.io/aeroeva/}}.

%% file: figures/aerotask_teaser.tex
\begin{figure}[!ht]
  \centering
  \setlength{\abovecaptionskip}{3pt}
  \includegraphics[width=0.95\linewidth]{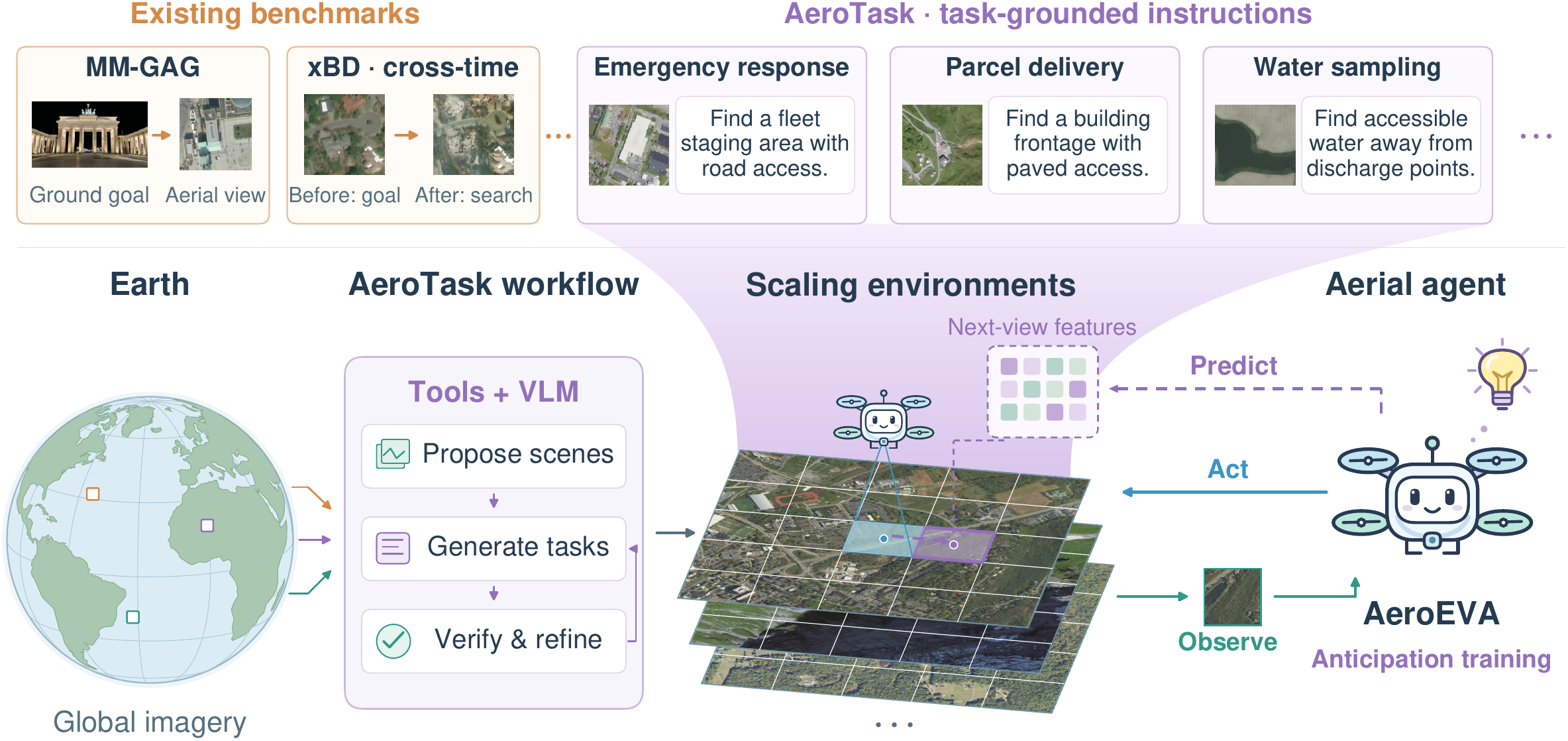}
  \caption{\textbf{\emph{Can an aerial agent actively navigate and search for
  goals specified through images or human instructions?}}
  Our AeroTask workflow turns sampled Earth imagery into task-grounded
  environments at scale (purple gradient), complementing image-based benchmarks
  (orange) with application-grounded instructions (purple). AeroEVA learns to
  anticipate movement consequences through transition prediction.}
  \label{fig:aerotask-teaser}
\end{figure}

%% file: sections/introduction.tex
\section{Introduction}
\label{sec:introduction}

\emph{Embodied aerial search} is a fundamental capability for aerial
agents: actively navigating a partially observed area to locate and
reach a human-specified goal. We study its \emph{active geo-localization}
(AGL) formulation, in which an agent uses successive local aerial views
to reach an image- or language-specified target within a limited
movement budget~\citep{pirinen2022aerial,sarkar2024gomaa, mi2025geoexplorer}. Prior AGL work highlights
its importance for search-and-rescue, where limited field of view, battery
life, and urgency make efficient exploration essential~\citep{pirinen2022aerial,sarkar2024gomaa, mi2025geoexplorer}.
The same capability can support infrastructure inspection, delivery-site
selection, and emergency response (Figure~\ref{fig:aerotask-teaser}).

Efficient search requires anticipating what a movement will reveal and
using that anticipation to select actions (Figure~\ref{fig:motivation}).
In our image-based simulator built from real aerial and satellite imagery,
agent trajectories provide observed transitions as direct supervision for
learning movement consequences. Inspired by work that derives auxiliary
supervision from environmental transitions~\citep{wang2026envrl, liu2026comap},
we use visual and semantic changes to learn how actions affect local aerial
views. Local spatial dependence supports predicting nearby content even
when entire unseen regions are difficult to infer. Learning to predict,
however, does not by itself ensure that a language policy can use predictive
representations or determine which movement best serves the search goal.
We therefore connect visual prediction to language reasoning through
textual transition supervision, and turn predicted outcomes into explicit
goal-compatibility evidence for action selection. This second role draws on
goal-directed evaluation of latent predictions, as in DINO-WM~\citep{zhou2025dino}.
Together, these two roles connect learning from observed transitions with
using predicted transitions to assess candidate actions before acting.

\begin{wrapfigure}{R}{0.6\textwidth}
  \input{figures/teaser}
\end{wrapfigure}

Our agent, \textbf{AeroEVA}, combines \emph{Aero} (aerial) with \emph{EVA}
(Envision, Verify, and Act). Conditioned on an action, it predicts DINOv3 features~\citep{simeoni2025dinov3}
of patches in the next region closest to the current view. This visual objective updates the
VLM's vision tower, while \emph{textual environmental feedback} converts observed
transitions into structured language targets. Predicting these semantic changes
from visual features, actions, and interaction context trains the decoder to use
the tower's predictive representations. A \emph{goal-compatibility verifier tool} compares predicted
features for candidate movements with an aerial-image goal before a candidate
movement is executed. The policy
uses its goal-adjacency judgment to assess when this local evidence is relevant,
then combines the scores with observations and history to select actions.

\Needspace{5\baselineskip}
Our contributions are threefold:
\begingroup
\settowidth{\labelwidth}{\labelitemi}
\setlength{\labelsep}{0.5em}
\setlength{\leftmargini}{\dimexpr\labelwidth+\labelsep\relax}
\setlength{\topsep}{4pt}
\setlength{\partopsep}{0pt}
\setlength{\itemsep}{3pt}
\setlength{\parsep}{0pt}
\begin{itemize}
    \item \textbf{World modeling for aerial foresight.} We develop \emph{Envision} through action-conditioned prediction of neighboring patch tokens and textual transitions, connecting spatial prediction in the vision tower to semantic reasoning in the decoder.
    \item \textbf{Foresight-guided VLM policy learning.} We turn predicted features into one-step goal-compatibility evidence (\emph{Verify}) and train a policy to use it (\emph{Act}) through joint action--transition SFT followed by multi-turn RL.
    \item \textbf{AeroTask and empirical evaluation.} We evaluate search, geographic transfer, and goal-modality transfer, and introduce AeroTask: 696 tasks across 13 application scenarios, constructed through an agentic workflow for task-grounded language goals. The workflow scales environment construction for aerial embodied agents.
\end{itemize}
\endgroup

%% file: figures/teaser.tex
\centering
\setlength{\abovecaptionskip}{3pt}
\includegraphics[width=\linewidth,trim=0 20bp 0 0,clip]{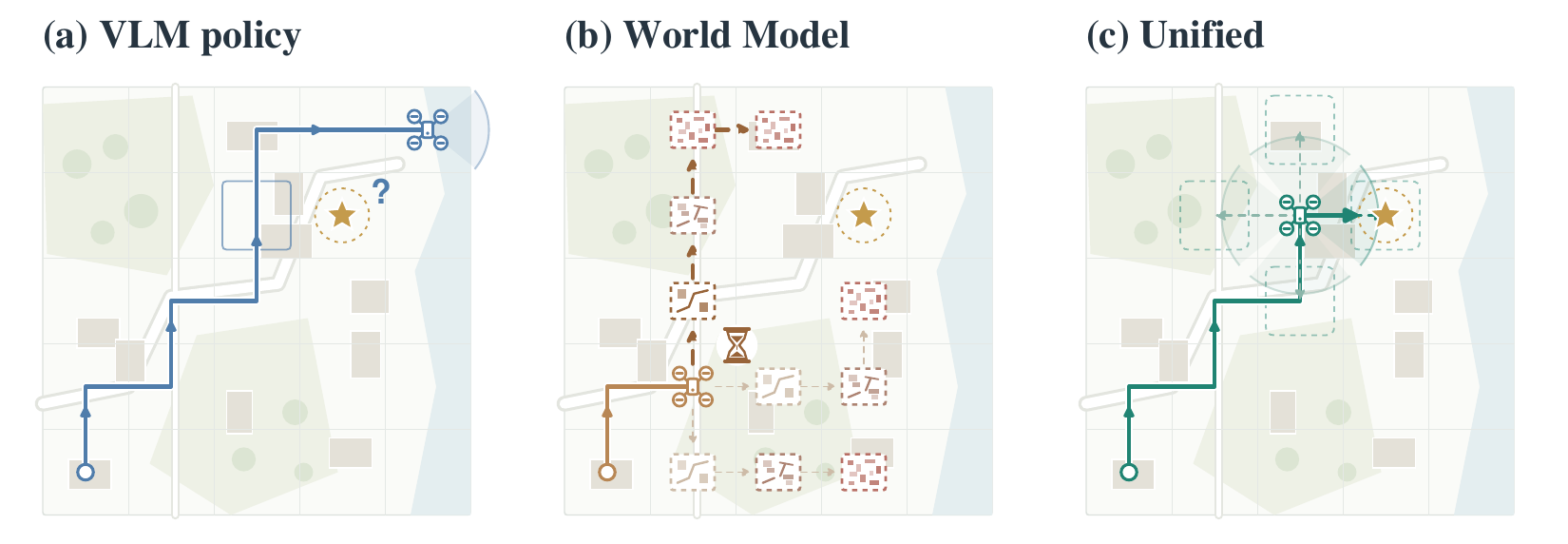}
\caption{\textbf{AeroEVA combines latent foresight with VLM reasoning for effective search.}
(a) Reward-driven VLM policies can miss nearby goals due to overfitting.
(b) World models enable counterfactual evaluation of candidate actions, but latent
rollouts are costly and can accumulate prediction errors.
(c) Joint training teaches the agent the consequences of movement; the VLM integrates
one-step predictions with goals and history to select actions, addressing missed nearby goals
without costly rollouts. Solid and dashed paths denote movement and prediction, respectively.}
\label{fig:motivation}

%% file: sections/related_work.tex
\section{Related Work}
\label{sec:related-work}

\paragraph{Active geo-localization and embodied aerial agents.}
\label{sec:rw-agl}
Aerial embodied agents can support urban life through language-guided navigation~\citep{liu2023aerialvln,gao2026openfly,lee2025citynav} and autonomous object search~\citep{ji2026towards,xiao2025uav}.
Active geo-localization (AGL) is an embodied aerial search task in which an agent navigates through partially observed overhead imagery to reach a target specified by an aerial image, a ground-level image, or text within a limited movement budget~\citep{sarkar2024gomaa}.
Goals specify what to find, and the agent chooses movements to acquire observations and locate the hidden target without route instructions.
The grid of real overhead imagery supports geographic expansion without scene-specific 3D reconstruction, while abstracting flight dynamics.

Within AGL, AiRLoc learns aerial search policies with RL~\citep{pirinen2022aerial}.
GOMAA-Geo combines cross-modal alignment, goal-aware action pretraining, and RL~\citep{sarkar2024gomaa}.
GeoExplorer jointly models actions and state transitions, using state-prediction error as an intrinsic reward for exploration during RL~\citep{mi2025geoexplorer}.
For aerial VLN, WorldVLN combines latent world prediction with waypoint decoding~\citep{zhao2026worldvln}.
Our method predicts neighboring-view patch features and computes goal-compatibility scores for candidate grid moves, providing explicit evidence to the VLM policy during action selection.

\paragraph{Predictive visual representations.}
\label{sec:rw-predictive}
I-JEPA and V-JEPA learn predictive representations through masked image and video feature prediction~\citep{assran2023self,bardes2024revisiting}.
Self-predictive representations add action-conditioned latent prediction for model-free RL~\citep{schwarzer2020data}, while DINO-WM and V-JEPA 2 learn visual dynamics for planning and robotic control~\citep{zhou2025dino,assran2025v}.
Recent work transfers predictive knowledge to VLMs: World2VLM derives spatial-reasoning supervision from camera-conditioned future views~\citep{zhang2026world2vlm}, and GeoWorld-VLM distills geometric structure from video world models into the VLM's visual pathway~\citep{gu2026geoworld}.
Beyond video prediction and 3D spatial understanding, we study which prediction targets yield action-sensitive geospatial representations across non-overlapping aerial views.

\paragraph{World modeling for policy learning.}
\label{sec:rw-agent-wm}
SPA initializes textual state and transition modeling through SFT before RL~\citep{chen2025internalizing}, while VAGEN rewards explicit state estimation and transition reasoning during multi-turn RL~\citep{wang2025vagen}.
EnvRL, PaW, and TAPO incorporate textual environment-transition supervision into policy optimization~\citep{wang2026envrl,lu2026policy,li2026tapo}.
Recent work extends predictive supervision to visual representations: GLANCE aligns linguistic future-state predictions with visual latents and uses prediction error to drive curiosity during RL~\citep{li2026you}; FutureNav jointly learns navigation actions, dynamics, and future spatial states~\citep{zhang2026futurenav}.
We jointly learn actions, multimodal transitions during SFT, choosing neighboring-patch prediction targets through analysis of aerial spatial dynamics.

\paragraph{World-model--agent interaction.}
\label{sec:rw-wm-tools}
Navigation World Models simulates action-conditioned visual futures to plan trajectories or rank candidates proposed by an external policy~\citep{bar2025navigation}.
Astra supplies imagined views from a camera-conditioned simulator~\citep{zhu2026thinking}, while CoMAP uses textual world-model feedback for policy reflection~\citep{liu2026comap}.
Simulation access alone does not ensure effective use of predicted outcomes~\citep{qian2026current}.
Latent world models offer interfaces beyond generated images: FOREWARN turns predicted latent trajectories into behavior narrations for VLM-based selection of candidate plans~\citep{wu2025foresight}, and $\omega$-EVA uses imagined latent consequences to directly refine proposed action chunks~\citep{sun2026omega}.
Our VLM selects moves by combining goal-compatibility scores from one-step local latent predictions with the aerial-image goal, current observation, and history.

%% file: sections/problem_formulation.tex
\section{Problem Formulation}
\label{sec:problem}

An active geo-localization episode $e=(I,p_0,g,p_g)$ specifies overhead
imagery $I$, start $p_0$, goal description $g$, and hidden target
$p_g$~\citep{sarkar2024gomaa,mi2025geoexplorer}.
On an $H\times W$ grid of non-overlapping patches, the agent observes
local patch $o_t$ at $p_t$ and chooses
$a_t\in\mathcal{A}=\{\texttt{up},\texttt{down},\texttt{left},\texttt{right}\}$:
\vspace{-3pt}
\begin{equation}
\label{eq:search-observation}
p_{t+1}=\mathcal{T}(p_t,a_t),\qquad
o_{t+1}=\mathcal{O}(I,p_{t+1}).
\vspace{-3pt}
\end{equation}
The grid abstracts flight dynamics; off-grid moves consume one step
without displacement.

The VLM policy $\pi_\theta(a_t\mid h_t,g)$ parses actions from generated
responses. History $h_t$ includes local observations, actions, responses,
current position, step count, and valid directions; $I$ and $p_g$ remain
hidden. Search ends on goal entry or after $B$ moves, without a stop action.
We maximize success over episodes $e\sim\mathcal{D}$ and policy trajectories:
\vspace{-3pt}
\begin{equation}
\label{eq:search-objective}
J(\theta)=
\mathbb{E}_{e\sim\mathcal{D},\,\pi_\theta}
\left[
\mathbf{1}\!\left\{\exists\,t\in\{0,\ldots,B\}:\ p_t=p_g\right\}
\right].
\vspace{-3pt}
\end{equation}

%% file: sections/method.tex
\section{Method}
\label{sec:method}

AeroEVA unifies policy learning and world modeling through
\emph{Envision, Verify, and Act} (EVA;
Figure~\ref{fig:method}).
Visual and textual transition supervision develop anticipation;
a frozen verifier compares predicted outcomes with aerial-image goals,
and the policy combines this evidence with observations and history.
Joint action--transition SFT trains these capabilities before multi-turn
RL refines decision making; Appendix~\ref{app:method} gives implementation details.

\input{figures/method_overview}

\subsection{Envision: Multimodal World Modeling for VLM Agents}
\label{sec:method-prediction}

Offline random walks through training grids supply recorded transitions
$(o_t,a_t,o_{t+1})$: an observation, executed action, and resulting view.
These provide visual targets and semantic transition labels for \emph{Envision}.

\paragraph{Visual latent transition supervision.}
We predict \emph{neighboring patch tokens}: DINOv3~\citep{simeoni2025dinov3} features of a single
neighboring row (or column, depending on the action) in the next cell,
using nearby current-view tokens. This local target follows the distance
decay of spatial dependence.

Let $E_\theta$ be the vision encoder within the VLM policy
$\pi_\theta$, where $\theta$ denotes all VLM parameters, and
let $f_\phi$ be the visual predictor with parameters $\phi$.
The post-merger tokens $E_\theta(o_t)\in\mathbb{R}^{n\times n\times d_v}$
of our Qwen3-VL backbone~\citep{bai2025qwen3} are taken before
they enter the language decoder. We use a patch-selection operator
$S_a(X,w)$ to extract a band of width $w$ from the side of a
token grid $X$ in direction $a$. The predictor maps this band
to neighboring patch tokens in the next observation:
\vspace{-3pt}
\begin{equation}
\label{eq:visual-prediction}
X_t^a=S_a(E_\theta(o_t),w),\qquad \widehat Z_{t+1}^{a}=f_\phi(X_t^a,a).
\vspace{-3pt}
\end{equation}
Here $\widehat Z_{t+1}^{a}\in\mathbb{R}^{K\times d_z}$ contains the
predicted neighboring patch tokens. The frozen target encoder
$E_{\mathrm{DINO}}$ is a DINOv3
ViT-L/16~\citep{simeoni2025dinov3} that supplies a $K\times K$
grid of $d_z$-dimensional tokens. Write $\bar a$ for the direction
opposite $a$.
For a recorded transition $(o_t,a_t,o_{t+1})$, the target is
$Z_{t+1}=S_{\bar a_t}(E_{\mathrm{DINO}}(o_{t+1}),1)$.
We minimize the mean squared error between token-normalized
predictions and targets:
\vspace{-3pt}
\begin{equation}
\label{eq:visual-loss}
\mathcal{L}_{\mathrm{vis}}(\theta,\phi)=\frac{1}{K}\,
\mathbb{E}_{(o_t,a_t,o_{t+1})\sim\mathcal{D}_{\mathrm{tr}}}
\left[\left\|\mathcal{N}(\widehat Z_{t+1}^{a_t})-
\mathcal{N}(Z_{t+1})\right\|_F^2\right],
\vspace{-3pt}
\end{equation}
where $\mathcal{D}_{\mathrm{tr}}$ is the recorded transition set,
$\mathcal{N}(X)_j=X_j/\|X_j\|_2$ normalizes each token, and
$\|\cdot\|_F$ denotes the Frobenius norm. This equals the mean
tokenwise loss $2(1-\cos)$, with fixed, detached target features.
It directly trains the vision tower and predictor to model post-navigation
observation changes, motivated by weaker representations of environment
dynamics in deeper language layers
(Figure~\ref{fig:invdyn}). The predictor is goal-independent;
goal conditioning enters the tool comparison in Section~\ref{sec:method-tool}.

\paragraph{Predictor design.}
The predictor applies local convolutions along the selected token row
or column. Action conditioning enters through token selection and a
learned action embedding. Appendix~\ref{app:visual-predictor} gives the
layer dimensions, feature alignment, and token ordering.

\paragraph{Textual transitions for language reasoning.}
\label{sec:method-transition}
Textual transition supervision trains the language decoder to use the
tower's predictive features: given current visual tokens, interaction
context, and action, it predicts next-view land cover, entry
content, coverage changes, and salient objects. Offline semantic maps
supply these labels; neither maps nor labels enter observation prompts.
Generated after the action, this text shapes the policy through joint SFT
(Section~\ref{sec:method-joint}). Appendix~\ref{app:text-targets}
details the schema and label rules.

\subsection{Verify and Act: Foresight-Guided Decision Making}
\label{sec:method-tool}

\emph{Verify} turns predicted movement consequences into goal-compatibility
evidence and pairs it with the policy's goal-adjacency judgment.
\emph{Act} uses this evidence together with observations and interaction
history to choose the next move.

\paragraph{Candidate outcome prediction.}
We reuse the visual predictor from Section~\ref{sec:method-prediction}
as a foresight tool, available only for aerial-image goals $g$. For each legal action
$a$, it evaluates Eq.~\ref{eq:visual-prediction} to predict neighboring
patch tokens. The tool uses a matched, frozen vision
encoder $E_{\theta_0}$ and predictor $f_{\phi_0}$; the initialization
of this snapshot is described in Section~\ref{sec:method-joint}.

\paragraph{Verify: score compatibility and assess proximity.}
Let $Z_g^a=S_{\bar a}(E_{\mathrm{DINO}}(g),1)$ denote the goal
patch tokens at the positions selected for action $a$. We define goal compatibility
through the normalized latent distance:
\vspace{-3pt}
\begin{equation}
\label{eq:foresight-score}
c_t(a)=1-\frac{1}{2K}\left\|\mathcal{N}(\widehat Z_{t+1}^{a})-\mathcal{N}(Z_g^a)\right\|_F^2.
\vspace{-3pt}
\end{equation}
This score equals the mean cosine similarity of aligned patch
tokens, so larger values indicate greater goal compatibility.
It uses the same normalized feature distance as
Eq.~\ref{eq:visual-loss}, with the selected goal patch tokens as the target.
It is computed from the current observation and the goal alone, without
access to the unseen neighboring view. The goal need not share acquisition time with
the search imagery; Section~\ref{sec:exp-generalization} pairs
pre-disaster goals with post-disaster observations.

Alongside the verifier scores, the policy generates its own
goal-adjacency belief $\widehat b_t$ before the action. Its target is
$b_t=\mathbf{1}\{\|p_t-p_g\|_1=1\}$: whether the goal lies within
the verifier's one-step horizon. When the goal is adjacent, the
comparison directly tests a candidate goal location, and the belief
tells the policy when this holds. The scores are input evidence,
while the belief is a policy output that assesses proximity from
observations and history. Training goal
positions supply belief labels without entering observation prompts;
Section~\ref{sec:method-joint} describes the supervision and reward.

\paragraph{Act: select and execute a move.}
The four directional scores are inserted into the observation
prompt, with unavailable entries represented by \texttt{null}.
The policy weighs them against its observations and history to
choose a move. This is
explicit, world-model-based counterfactual lookahead over
one-step actions. After executing a move, the agent receives
a real observation and repeats the process rather than
recursively rolling out predicted latents.

\subsection{Unified Policy Learning and World Modeling}
\label{sec:method-joint}

\paragraph{Joint action--transition SFT.}
For each state in the trajectories from
Section~\ref{sec:method-prediction}, we retain the recorded behavior
action $a_t$ and assign an optimal action label $a_t^\star$ that reduces Manhattan
distance to the goal. Action supervision uses $a_t^\star$, whereas visual and semantic
transition targets describe the observed successor under
$a_t$.
This shortest-path supervision follows the pretraining of
GOMAA-Geo~\citep{sarkar2024gomaa} and GeoExplorer~\citep{mi2025geoexplorer},
which likewise label each step of a random move sequence with the moves
that reduce the distance to the goal.
A single weighted token loss $\mathcal{L}_{\mathrm{tok}}$
supervises the action, goal-adjacency belief, next-view description,
and response format. We combine it with visual prediction:
\vspace{-3pt}
\begin{equation}
\label{eq:sft-objective}
\mathcal{L}_{\mathrm{SFT}}=
\mathcal{L}_{\mathrm{tok}}+0.5\mathcal{L}_{\mathrm{vis}}.
\vspace{-3pt}
\end{equation}
We first initialize the VLM and predictor through action imitation
and visual transition learning. The resulting snapshot
$(\theta_0,\phi_0)$ supplies the frozen verifier in
Section~\ref{sec:method-tool}. We then train the full VLM and predictor
with Eq.~\ref{eq:sft-objective}, while this independent scoring branch
remains fixed.

During full joint SFT and subsequent GRPO~\citep{shao2024deepseekmath}, we drop tool evidence
with probability $p=0.5$ per trajectory or episode, keeping its
availability fixed across turns. The policy thus learns goal-adjacency
judgments and action selection both with and without foresight evidence.
Appendices~\ref{app:text-targets} and~\ref{app:sft-recipe} provide
supervision and training details; Section~\ref{sec:exp-ablation}
defines the component ablations.

\paragraph{Multi-turn RL refinement.}
\label{sec:method-rl}

Starting from the joint-SFT checkpoint, multi-turn
GRPO~\citep{shao2024deepseekmath,wang2025vagen} refines \emph{Verify} and
\emph{Act} through interaction. It samples
$G=8$ trajectories sharing the goal, start state, and tool-availability
mask. Rewards score goal reaching, response-format compliance, and
belief accuracy, without distance-progress shaping. Group-relative
trajectory advantages supervise all generated assistant tokens with
entropy regularization.

RL updates the full VLM, including its vision tower, while the matched
tool encoder and predictor remain frozen. Direct visual prediction and
next-view semantic reconstruction losses are disabled.
Appendix~\ref{app:rl-recipe} gives the advantage normalization, trajectory
objective, reward weights and gates, and optimization settings.

%% file: figures/method_overview.tex
\begin{figure}[!htbp]
  \centering
  \includegraphics[width=0.9\linewidth]{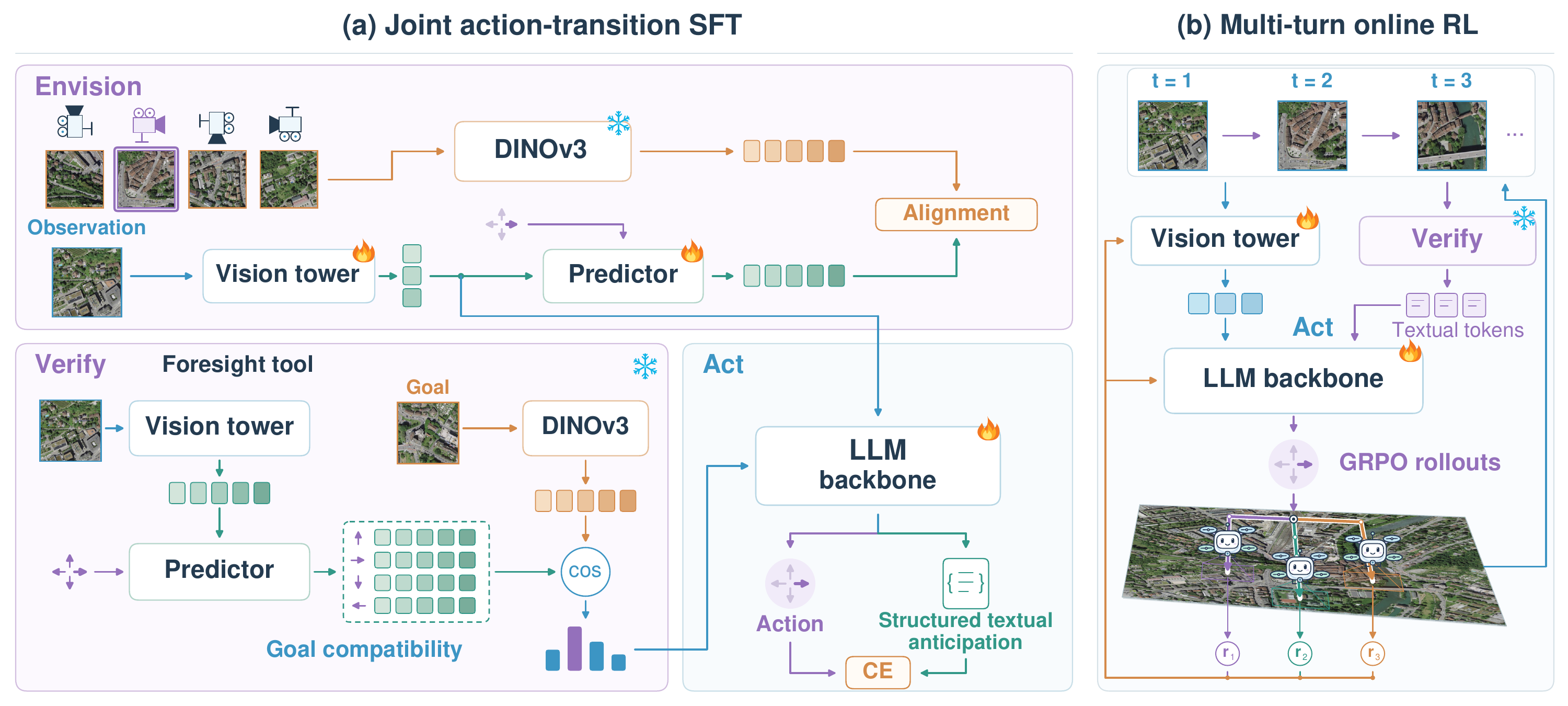}
  \caption{\textbf{AeroEVA: Envision, Verify, and Act.}
  (a) Joint action--transition SFT. \emph{Envision} aligns predicted
  neighboring patch tokens with frozen DINOv3 targets from direction-matched
  GT views; the purple-outlined view matches the illustrated rightward action.
  \emph{Verify} compares four directional latent predictions with goal
  features via cosine similarity to obtain goal-compatibility evidence.
  \emph{Act} combines visual
  tokens and textual evidence in the LLM to generate actions and structured
  textual anticipation under shared cross-entropy loss (CE,
  $\mathcal{L}_{\mathrm{tok}}$).
  (b) Multi-turn online GRPO retains frozen \emph{Verify}, which supplies
  textual evidence for \emph{Act}.
  Flames and snowflakes mark trainable and frozen modules, respectively.}
  \label{fig:method}
\end{figure}

%% file: sections/experiments.tex
\section{Experiments}
\label{sec:experiments}

\subsection{Experimental Setup}
\label{sec:exp-setup}

\paragraph{Evaluation protocol.}
We follow the search setting and established benchmark protocols of
GOMAA-Geo and GeoExplorer~\citep{sarkar2024gomaa,mi2025geoexplorer}:
$5\times5$ grids, four movement actions, and a budget of $B=10$ moves.
Success means reaching the goal cell within the budget. We denote the
initial Manhattan distance by $C=\lVert p_0-p_g\rVert_1$.
Dataset-specific sampling details are in Appendix~\ref{app:eval-protocol}.

\paragraph{Distance range and reporting.}
On $5\times5$ grids, $C7$ and $C8$ have only 16 and four ordered
start--goal geometries, respectively, so success can reflect
geometry-specific strategies. We therefore restrict training
initializations to $C3$--$C6$ and average results over this range for
the core ablation (Table~\ref{tab:transition_ablation}) and AeroTask.
Following prior benchmark protocols, we report $C4$--$C8$ results
and their Avg on established benchmarks, alongside the $C4$--$C6$ mean.
We select checkpoints on in-distribution validation episodes and use
greedy decoding.

\paragraph{Benchmark datasets.}
MASA~\citep{pirinen2022aerial} supplies training and
in-domain evaluation scenes. We test transfer across time on
xBD-disaster~\citep{gupta2019xbd}; across regions on
SwissView100~\citep{mi2025geoexplorer}, MM-GAG~\citep{sarkar2024gomaa},
and xBD-pre; across grid resolution on MASA $10\times10$; and across goal
modalities on MM-GAG and SwissViewMonuments~\citep{mi2025geoexplorer}.
AeroTask evaluates task-grounded language goals
without tool evidence. Appendix~\ref{app:eval-protocol} details each protocol.

\paragraph{Baselines and policy backbones.}
We compare against Random, PPO~\citep{schulman2017proximal},
AiRLoc~\citep{pirinen2022aerial}, Decision Transformer
(DiT)~\citep{chen2021decision},
GOMAA-Geo~\citep{sarkar2024gomaa},
GeoExplorer~\citep{mi2025geoexplorer}, and DINO-WM~\citep{zhou2025dino}.
With Qwen3-VL-4B~\citep{bai2025qwen3}, we include zero-shot inference,
cold-start GRPO, Action SFT + GRPO, and a GeoExplorer-Qwen reimplementation,
alongside AeroEVA (SFT) and AeroEVA (SFT + GRPO).
We also include GPT-5.4-mini~\citep{openai2026gpt54mini} as a zero-shot baseline.
Implementation details and result sources are in
Appendix~\ref{app:baseline-details}.

\subsection{What visual representations do we need for policy learning?}
\label{sec:exp-repr}

\begin{figure}[!htbp]
\centering
\small
\setlength{\abovecaptionskip}{3pt}
\begin{minipage}[t]{0.47\linewidth}
\vspace{0pt}
\centering
\includegraphics[width=0.9\linewidth]{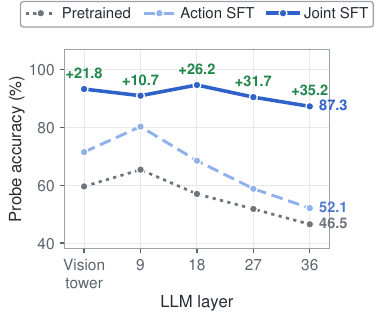}
\caption{\textbf{Do VLM representations capture environment dynamics?}
We probe inverse dynamics by predicting actions from consecutive views.
Green: Joint SFT minus Action SFT.}
\label{fig:invdyn}
\end{minipage}\hfill
\begin{minipage}[t]{0.47\linewidth}
\vspace{0pt}
\centering
\includegraphics[width=0.9\linewidth]{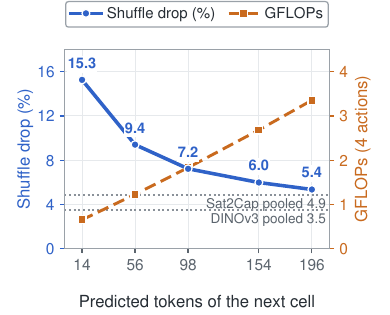}
\caption{\textbf{How far into the next cell should prediction reach?}
Cosine drop under shuffled actions (left) and head cost (right)
as the target grows from the nearest row (14 tokens) to the whole next cell (196).}
\label{fig:target-depth}
\end{minipage}
\end{figure}

We examine how visual representations encode action-dependent dynamics
and which prediction targets preserve action sensitivity. An inverse-dynamics
probe recovers the intervening action from adjacent views (four classes; chance $25\%$). Readouts share
the architecture and MASA training/evaluation splits
(Figure~\ref{fig:invdyn}). Action SFT and Joint
action--transition SFT use matched data, training budgets, schedules,
and trainable VLM parameters; Joint SFT additionally trains the
6.0M-parameter visual prediction head. Appendix~\ref{app:probe-protocol} provides
protocol details and uncertainty estimates.

\paragraph{Environment dynamics across representation depth.}
Action SFT improves dynamics decodability at the vision tower, but
decodability declines in deeper decoder layers (Figure~\ref{fig:invdyn}).
This motivates supervising predictions of post-navigation features at
the vision tower (Eq.~\ref{eq:visual-loss}). Joint visual and textual
supervision improves decodability at both the tower and deeper layers.

\paragraph{Prediction targets and action sensitivity.}
Predicting the nearest row of the next cell best preserves action sensitivity
at the lowest patch-level cost (Figure~\ref{fig:target-depth}). Extending
coverage makes prediction harder and less action-dependent, while pooled
features can achieve high similarity with weak action sensitivity.
These findings support local patch targets for learning action-dependent dynamics.

\subsection{Main Results}
\label{sec:exp-main}

\paragraph{Strong SFT initialization and further gains from RL.}
AeroEVA (SFT) reaches 71.8\% Avg on MASA test (Table~\ref{tab:main}), above every
baseline evaluated on our episodes: released GOMAA-Geo (64.6\%), GeoExplorer
under its original protocol (66.4\%), the $C3$--$C6$ retrained baselines, and the same-backbone
GeoExplorer-Qwen (47.9\%). Multi-turn GRPO raises
success to 86.1\%, a 14.3-point gain and the highest Avg and $C4$--$C6$ mean
in Table~\ref{tab:main}. Section~\ref{sec:exp-ablation}
examines the contributions of transition supervision and verifier evidence.

\begin{table}[!htb]
\caption{\textbf{Comparing policy learning and latent world-model planning on MASA.}
Test success (\%) with $B=10$; Avg: mean over $C4$--$C8$.
$\ast$: results excerpted from GeoExplorer~\citep{mi2025geoexplorer}; remaining rows: our evaluation.}
\label{tab:main}
\centering
\small
\setlength{\tabcolsep}{4pt}
\begin{tabular}{l ccccc c c}
\toprule
Method & $C4$ & $C5$ & $C6$ & $C7$ & $C8$ & Avg & $C4$--$C6$ \\
\midrule
\multicolumn{8}{l}{\textit{Original training protocols}} \\
Random$^{\ast}$ & 14.1 & 5.8 & 6.4 & 2.5 & 2.4 & 6.2 & 8.8 \\
PPO$^{\ast}$ & 14.3 & 17.8 & 19.2 & 22.7 & 26.0 & 20.0 & 17.1 \\
AiRLoc$^{\ast}$ & 17.9 & 15.6 & 21.3 & 24.2 & 23.9 & 20.6 & 18.3 \\
DiT$^{\ast}$ & 20.1 & 29.6 & 35.7 & 42.2 & 45.6 & 34.6 & 28.4 \\
GOMAA-Geo & 41.8 & 50.1 & 71.7 & 80.7 & 78.9 & 64.6 & 54.5 \\
GeoExplorer & 43.0 & 50.9 & 76.8 & 80.0 & 81.5 & 66.4 & 56.9 \\
\midrule
\multicolumn{8}{l}{\textit{Zero-shot}} \\
Qwen3-VL-4B & 13.2 & 9.2 & 5.1 & 2.1 & 1.6 & 6.2 & 9.2 \\
GPT-5.4-mini & 33.9 & 26.4 & 27.9 & 19.1 & 18.8 & 25.2 & 29.4 \\
\midrule
\multicolumn{8}{l}{\textit{Our training protocol ($C3$--$C6$ only)}} \\
GOMAA-Geo & 40.1 & 50.4 & 72.5 & 81.1 & 80.7 & 65.0 & 54.3 \\
GeoExplorer & 41.9 & 45.6 & 54.3 & 59.4 & 52.8 & 50.8 & 47.3 \\
GeoExplorer-Qwen & 40.8 & 46.5 & 60.3 & 45.5 & 46.4 & 47.9 & 49.2 \\
DINO-WM & 63.5 & 49.2 & 50.5 & 36.1 & 36.1 & 47.1 & 54.4 \\
\rowcolor[gray]{0.94}
AeroEVA (SFT) & 54.3 & 64.0 & 78.3 & 86.4 & 76.0 & 71.8 & 65.5 \\
\rowcolor[gray]{0.94}
AeroEVA (SFT + GRPO) & 75.9 & 78.7 & 92.7 & 92.0 & 91.1 & 86.1 & 82.4 \\
\rowcolor[gray]{0.94}
\quad tool off & 51.3 & 61.1 & 81.9 & 86.5 & 73.4 & 70.8 & 64.8 \\
\bottomrule
\end{tabular}
\end{table}

\begin{figure}[!htb]
\centering
\begin{minipage}[t]{0.53\linewidth}
  \vspace{0pt}
  \centering
  \makeatletter
  \def\@captype{figure}
  \makeatother
  \includegraphics[trim=144bp 0bp 0bp 0bp,clip,width=\linewidth]{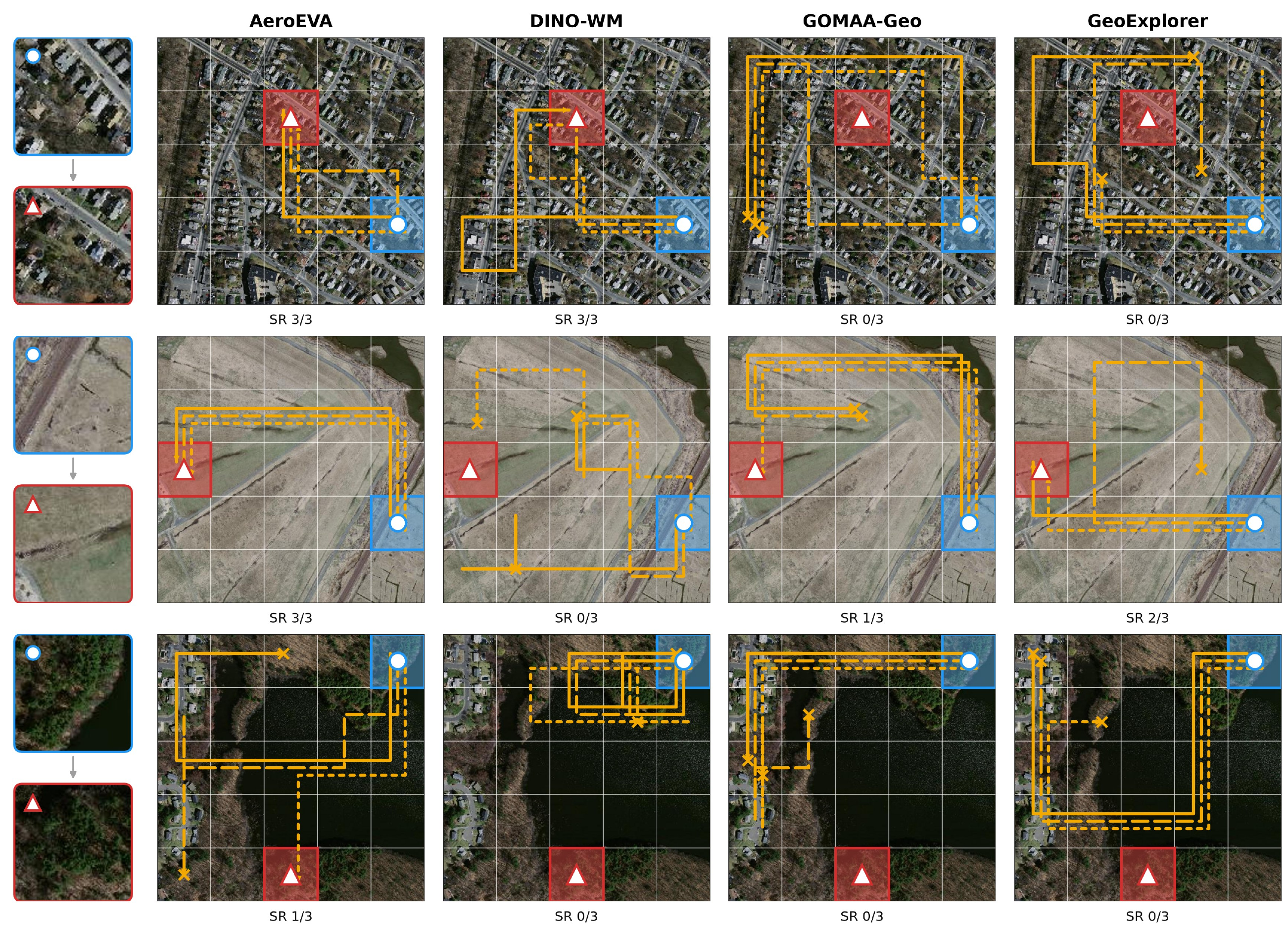}
  \caption{\textbf{Qualitative comparison on MASA.}
  Rows show fixed validation episodes at $C4$, $C5$, and $C6$.
  Circles and triangles mark starts and goals.
  Line styles distinguish three sampled roll-outs per method;
  crosses mark failed endpoints, and SR counts successful roll-outs.}
  \label{fig:qualitative}
\end{minipage}\hfill
\begin{minipage}[t]{0.44\linewidth}
\vspace{0pt}
\noindent\textbf{Qualitative analysis.}
In Figure~\ref{fig:qualitative}, GOMAA-Geo and GeoExplorer repeatedly
pass through goal-adjacent cells without stepping onto the goal: all of
their $C4$ roll-outs fail, and at $C5$ they succeed in one and two of
three. AeroEVA follows the road network without detours at $C4$ and
reaches the $C5$ goal in every roll-out.
DINO-WM's three-step planner succeeds at $C4$ but struggles at $C5$,
illustrating the limits of short-horizon planning.
The $C6$ lake scene exposes a shared failure mode: homogeneous views
provide few cues for crossing to the far shore, and AeroEVA succeeds
in only one of three roll-outs.
Actions are sampled to show behavioral variability; DINO-WM samples
only its first action from the planner's per-action scores.
Sampling details and further examples appear in
Appendix~\ref{sec:app-qualitative}.
\end{minipage}
\end{figure}

\subsection{Ablation Study}
\label{sec:exp-ablation}

Table~\ref{tab:transition_ablation} compares action-supervised variants and
RL baselines. Visual latent adds visual prediction; +text adds next-view
text targets, +tool adds verifier inputs and goal-adjacency targets,
and full combines both. GRPO starts from the pretrained policy or the
named SFT checkpoint; AeroEVA's scoring branch stays frozen.

\begin{table}[!htbp]
\centering
\small
\makeatletter
\let\aeroSavedAblationCaption\@makecaption
\long\def\@makecaption#1#2{\begingroup\small\aeroSavedAblationCaption{#1}{#2}\endgroup}
\makeatother
\setlength{\abovecaptionskip}{4pt}
\setlength{\belowcaptionskip}{2pt}
\begin{minipage}[t]{0.68\linewidth}
\vspace{0pt}
\caption{\textbf{Ablating transition supervision, verifier evidence, and RL.}
MASA validation success (\%); Avg.: mean over $C3$--$C6$.
IL: imitation learning. Bold: best in each block.}
\label{tab:transition_ablation}
\centering
\fontsize{8.5}{10}\selectfont
    \setlength{\tabcolsep}{2pt}
    \setlength{\aboverulesep}{1.5pt}
    \setlength{\belowrulesep}{1.5pt}
    \renewcommand{\arraystretch}{1.0}
    \begin{tabular}{@{}llrrrrr@{}}
        \toprule
        Stage & Method & $C3$ & $C4$ & $C5$ & $C6$ & Avg. \\
        \midrule
        \multirow{6}{*}{\textit{IL}} & Action SFT
        & 19.8 & 23.5 & 30.7 & 59.0 & 33.3 \\
        & \textbf{Joint action--transition SFT}
        & \textbf{44.0} & \textbf{53.8} & \textbf{63.6}
        & \textbf{77.8} & \textbf{59.8} \\
        & \quad Tool + text only
        & 20.7 & 25.8 & 34.8 & 57.3 & 34.7 \\
        & \quad Visual latent + tool only
        & 27.4 & 35.6 & 37.9 & 50.2 & 37.8 \\
        & \quad Visual latent + text only
        & 23.8 & 31.2 & 35.5 & 54.6 & 36.3 \\
        & \quad Visual latent only
        & 20.3 & 26.1 & 29.4 & 43.0 & 29.7 \\
        \midrule
        \multirow{3}{*}{\shortstack[l]{\textit{RL}}} & GRPO (cold start)
        & 31.6 & 42.8 & 55.8 & 78.7 & 52.2 \\
        & Action SFT + GRPO
        & 27.6 & 47.1 & 60.6 & 90.4 & 56.4 \\
        & \textbf{Our SFT + GRPO}
        & \textbf{62.5} & \textbf{75.2} & \textbf{77.8}
        & \textbf{92.4} & \textbf{77.0} \\
        \bottomrule
    \end{tabular}
\end{minipage}\hfill
\begin{minipage}[t]{0.29\linewidth}
\vspace{0pt}
\caption{\textbf{Measuring how RL changes goal judgment and verifier use.}
Acc./Bal.: per-turn / balanced accuracy of $\widehat b_t$.
Alt./Foll.: defined in the text. $\Delta$: + GRPO minus SFT (points).}
\label{tab:adjacency}
\centering
\fontsize{8.5}{10}\selectfont
\setlength{\tabcolsep}{2.5pt}
\renewcommand{\arraystretch}{1.0}
\begin{tabular*}{\linewidth}{@{\extracolsep{\fill}}lccc@{}}
\toprule
Metric & SFT & \shortstack{+ GRPO} & $\Delta$ \\
\midrule
Acc. & 67.2 & 82.4 & $+$15.2 \\
Bal. & 78.4 & 85.7 & $+$7.3 \\
Alt. & 70.9 & 74.7 & $+$3.8 \\
Foll. & 47.4 & 22.7 & $-$24.7 \\
\bottomrule
\end{tabular*}
\end{minipage}
\end{table}

\paragraph{Connecting foresight to action.}
Visual latent supervision alone falls below Action SFT (29.7\% versus
33.3\%), so predictive features must be connected to action.
Adding text or the tool configuration raises success to 36.3\% or
37.8\%; combining both reaches 59.8\%.

\paragraph{Imitation learning and RL refinement.}
Full SFT exceeds cold-start GRPO (52.2\%) and Action SFT + GRPO (56.4\%)
on the same backbone. Further GRPO raises its validation success from
59.8\% to 77.0\%, a 17.2-point gain, leading at every reported distance
(Table~\ref{tab:transition_ablation}).

\paragraph{Goal judgment and verifier use.}
After GRPO, goal-adjacency accuracy improves and the policy follows
misleading verifier scores less often when the goal is adjacent
(Table~\ref{tab:adjacency}). Alt.\ measures moves toward the goal when
the top-scoring action does not; Foll.\ measures following that top score
on such turns with the goal adjacent.
\begin{table}[!t]
\small
\makeatletter
\let\aeroMatchingCaption\@makecaption
\long\def\@makecaption#1#2{\begingroup\small\aeroMatchingCaption{#1}{#2}\endgroup}
\makeatother
\setlength{\abovecaptionskip}{4pt}
\setlength{\belowcaptionskip}{2pt}
\begin{minipage}[t]{0.40\linewidth}
\vspace{0pt}
\caption{\textbf{Flexible matching in Verify.}}
\label{tab:app-match-rule}
\centering
\fontsize{8.5}{10}\selectfont
\setlength{\tabcolsep}{2.5pt}
\begin{tabular}{@{}lcc@{}}
\toprule
Scoring rule & \shortstack{Verifier\\accuracy} & \shortstack{Search\\success} \\
\midrule
Ours & 90.1 & 86.1 \\
Full-grid similarity & 83.8 & 83.6 \\
Max over positions & 63.7 & 77.2 \\
No tool & -- & 70.8 \\
\bottomrule
\end{tabular}
\end{minipage}\hfill
\begin{minipage}[t]{0.57\linewidth}
\vspace{0pt}
\caption{\textbf{Source of textual labels.} Joint action--transition SFT,
MASA validation success (\%); Avg.: mean over $C3$--$C6$.}
\label{tab:text-label-source}
\centering
\fontsize{8.5}{10}\selectfont
\setlength{\tabcolsep}{2.5pt}
\begin{tabular}{@{}lccccc@{}}
\toprule
Text targets & $C3$ & $C4$ & $C5$ & $C6$ & Avg. \\
\midrule
None & 27.4 & 35.6 & 37.9 & 50.2 & 37.8 \\
Segmenter + rules (Ours) & 44.0 & 53.8 & 63.6 & 77.8 & 59.8 \\
Qwen3-VL-4B caption (image only) & 42.2 & 47.8 & 58.2 & 69.6 & 54.4 \\
\bottomrule
\end{tabular}
\end{minipage}
\end{table}
The verifier also supports more position-tolerant matching: applied at
test time without retraining, full-grid similarity keeps most of the gain
on MASA test (Table~\ref{tab:app-match-rule}). Ours matches the 14 predicted tokens
position by position to the goal's edge-aligned row or column; full-grid
similarity takes the best of all 14 rows and 14 columns; max over positions
matches each token to its best edge-aligned position, ignoring order.
Verifier accuracy is how often the best-scored action leads to an adjacent
goal.

\paragraph{Source of textual labels.}
Our text targets come from an off-the-shelf segmenter, SegEarth-OV3~\citep{li2025segearth3},
applied to the same aerial images the agent observes; fixed rules turn its
labels into structured text (Appendix~\ref{app:text-targets}). To remove
this external assistance, the untuned Qwen3-VL-4B writes the same structured
text from the current and next observations; we relabel all transitions this
way and retrain joint action--transition SFT with only the label file
changed. Our recipe benefits from the segmenter's external semantic
pseudo-labels, while these image-only targets retain 16.6 of the 22.0 points
that text targets add over training without them
(Table~\ref{tab:text-label-source}).

\subsection{Temporal, Spatial, and Goal Generalization}
\label{sec:exp-generalization}

We evaluate temporal, spatial, and goal generalization with the same
MASA-trained checkpoint, without adaptation, following established protocols
where available~\citep{sarkar2024gomaa,mi2025geoexplorer}.
Foresight is enabled only for aerial-image goals. Sampling details appear
in Appendix~\ref{app:eval-protocol}; additional per-distance results are in
Appendix~\ref{app:additional-nav-results}.

\begin{table}[!htbp]
\centering
\small
\makeatletter
\let\aeroSavedMakeCaption\@makecaption
\long\def\@makecaption#1#2{\begingroup\small\aeroSavedMakeCaption{#1}{#2}\endgroup}
\makeatother
\setlength{\abovecaptionskip}{4pt}
\setlength{\belowcaptionskip}{2pt}
\newsavebox{\aeroGeneralizationTable}
\newsavebox{\aeroCrossTimeTable}
\newsavebox{\aeroGridTransferTable}
\newsavebox{\aeroTaskTable}
\begin{lrbox}{\aeroCrossTimeTable}
\begin{minipage}[t]{0.485\linewidth}
\vspace{0pt}
\caption{\textbf{Cross-time search on xBD-disaster.}
Success (\%) with post-disaster observations and pre-disaster goals.}
\label{tab:xbd-disaster}
\centering
\fontsize{8.5}{10}\selectfont
\setlength{\tabcolsep}{2pt}
\renewcommand{\arraystretch}{1.0}
\begin{tabular}{
  >{\raggedright\arraybackslash}p{\dimexpr0.36\linewidth-2\tabcolsep\relax}
  *{5}{>{\centering\arraybackslash}p{\dimexpr0.128\linewidth-2\tabcolsep\relax}}}
\toprule
Method & $C4$ & $C5$ & $C6$ & $C7$ & $C8$ \\
\midrule
GOMAA-Geo & 37.0 & 47.4 & 67.3 & 75.8 & \textbf{77.9} \\
GeoExplorer & 40.9 & 41.0 & 50.2 & 49.5 & 38.8 \\
DINO-WM & 31.2 & 21.2 & 19.2 & 11.8 & 10.2 \\
\rowcolor[gray]{0.94}
\textbf{AeroEVA} & \textbf{57.4} & \textbf{66.4} & \textbf{82.5} & \textbf{83.7} & 73.2 \\
\bottomrule
\end{tabular}
\end{minipage}
\end{lrbox}
\begin{lrbox}{\aeroGeneralizationTable}
\begin{minipage}[t]{0.495\linewidth}
\vspace{0pt}
\caption{\textbf{Region and goal-modality transfer.}
Mean success (\%) over $C4$--$C8$.}
\label{tab:generalization}
\centering
\fontsize{8}{9.5}\selectfont
\setlength{\tabcolsep}{0.4pt}
\renewcommand{\arraystretch}{1.0}
\begin{tabular}{
  >{\raggedright\arraybackslash}p{\dimexpr0.30\linewidth-2\tabcolsep\relax}
  *{3}{>{\centering\arraybackslash}p{\dimexpr0.175\linewidth-2\tabcolsep\relax}}
  >{\centering\arraybackslash}p{\dimexpr0.175\linewidth-2\tabcolsep\relax}}
\toprule
Dataset & \shortstack{GOMAA-\\Geo}
 & \shortstack{Geo\\Explorer}
 & \shortstack{DINO-\\WM} & \shortstack{AeroEVA\\(ours)} \\
\midrule
\multicolumn{5}{l}{\textit{Aerial-image goals}} \\
SwissView100 & 57.3 & 42.0 & 10.8 & \textbf{75.2} \\
MM-GAG & 61.9 & 40.7 & 27.3 & \textbf{81.5} \\
xBD-pre & 60.3 & 43.0 & 17.9 & \textbf{77.3} \\
\midrule
\multicolumn{5}{l}{\textit{Ground-level-image goals}} \\
MM-GAG & 55.8 & 40.2 & --- & \textbf{74.8} \\
SwissViewMon. & 53.7 & 37.6 & --- & \textbf{73.4} \\
\midrule
\multicolumn{5}{l}{\textit{Text goals}} \\
MM-GAG & 60.4 & 45.0 & --- & \textbf{69.6} \\
\bottomrule
\end{tabular}
\end{minipage}
\end{lrbox}
\begin{lrbox}{\aeroGridTransferTable}
\begin{minipage}[t]{0.485\linewidth}
\vspace{0pt}
\caption{\textbf{Transfer to $10\times10$ MASA grids.}
Success (\%); $B=20$ for transfer. Retrained rows follow
\citet{mi2025geoexplorer}.}
\label{tab:masa10}
\centering
\fontsize{8.5}{10}\selectfont
\setlength{\tabcolsep}{2pt}
\renewcommand{\arraystretch}{1.0}
\begin{tabular}{
  >{\raggedright\arraybackslash}p{\dimexpr0.36\linewidth-2\tabcolsep\relax}
  *{5}{>{\centering\arraybackslash}p{\dimexpr0.128\linewidth-2\tabcolsep\relax}}}
\toprule
Method & $C14$ & $C15$ & $C16$ & $C17$ & $C18$ \\
\midrule
\multicolumn{6}{@{}l}{\textit{Retrained: $10\times10 \rightarrow 10\times10$}} \\
GOMAA-Geo & 26.0 & 27.0 & 29.2 & 24.1 & 22.0 \\
GeoExplorer & 28.8 & 31.2 & 33.5 & 30.7 & 31.5 \\
\midrule
\multicolumn{6}{@{}l}{\textit{Transfer: $5\times5 \rightarrow 10\times10$}} \\
GOMAA-Geo & 24.4 & 18.8 & 15.8 & 4.7 & 0.9 \\
GeoExplorer & 22.9 & 19.7 & 8.5 & 1.2 & 0.0 \\
DINO-WM & 4.6 & 3.5 & 3.4 & 2.2 & 3.5 \\
\rowcolor[gray]{0.94}
\textbf{AeroEVA} & \textbf{59.6} & \textbf{57.5} & \textbf{69.0} & \textbf{61.1} & \textbf{57.5} \\
\bottomrule
\end{tabular}
\end{minipage}
\end{lrbox}
\begin{lrbox}{\aeroTaskTable}
\begin{minipage}[t]{0.495\linewidth}
\vspace{0pt}
\caption{\textbf{Task-grounded search on AeroTask.}
Success (\%) with language goals and no tool evidence;
Avg: $C3$--$C6$ mean.}
\label{tab:aerotask}
\centering
\fontsize{8.5}{10}\selectfont
\setlength{\tabcolsep}{2pt}
\renewcommand{\arraystretch}{1.0}
\begin{tabular}{
  >{\raggedright\arraybackslash}p{\dimexpr0.36\linewidth-2\tabcolsep\relax}
  *{5}{>{\centering\arraybackslash}p{\dimexpr0.128\linewidth-2\tabcolsep\relax}}}
\toprule
Method & $C3$ & $C4$ & $C5$ & $C6$ & Avg \\
\midrule
GOMAA-Geo & 26.9 & 35.8 & 45.6 & 67.0 & 43.8 \\
GeoExplorer & \textbf{32.1} & 39.2 & 41.9 & 50.7 & 41.0 \\

\rowcolor[gray]{0.94}
\textbf{AeroEVA} & 29.1 & \textbf{51.6} & \textbf{57.8} & \textbf{83.0} & \textbf{55.4} \\
\bottomrule
\end{tabular}
\end{minipage}
\end{lrbox}
\begin{minipage}[t]{0.485\linewidth}
\vspace{0pt}
\usebox{\aeroCrossTimeTable}
\par\vspace{8pt}
\usebox{\aeroGridTransferTable}
\end{minipage}\hfill
\begin{minipage}[t]{0.495\linewidth}
\vspace{0pt}
\usebox{\aeroGeneralizationTable}
\par\vspace{8pt}
\usebox{\aeroTaskTable}
\end{minipage}
\end{table}

\paragraph{Temporal generalization under appearance change.}
AeroEVA's latent prediction abstracts away pixel-level details to learn
transferable predictive representations. On xBD-disaster~\citep{gupta2019xbd},
the agent searches post-disaster imagery using pre-disaster goal views.
The results (Table~\ref{tab:xbd-disaster}) support temporal generalization despite disaster-induced appearance changes.

\paragraph{Spatial transfer.}
Across SwissView100, MM-GAG, and xBD-pre, AeroEVA exceeds reproduced
GOMAA-Geo by 17.0--19.6 points (Table~\ref{tab:generalization}). On finer MASA grids
(Table~\ref{tab:masa10}), AeroEVA transferred from $5\times5$ reaches 60.9\% over
$C14$--$C18$, compared with 12.9\% and 10.5\% for GOMAA-Geo and GeoExplorer
under the same transfer, and exceeds both methods trained directly on
$10\times10$ grids at every distance.
Appendix~\ref{app:eval-protocol}
discusses the restricted long-distance geometries.

\paragraph{Goal-modality transfer.}
Despite training only with aerial-image goals, AeroEVA reaches
73.4--74.8\% with ground-photo goals and 69.6\% with MM-GAG text goals,
exceeding GOMAA-Geo by 19.0--19.7 and 9.2 points, respectively
(Table~\ref{tab:generalization}).
Swapping in another task's goal from the same dataset leads to only
limited changes in AeroEVA's success on MM-GAG and AeroTask
(Table~\ref{tab:app-goal-swap}). Under the standard AGL protocol, these
results show transfer of search behavior across goal modalities rather than
cross-modal goal grounding. Goal grounding does occur for aerial-image goals,
the modality AeroEVA was trained on, as shown on MASA test by the goal swap
(86.1 $\rightarrow$ 62.1) and by a new declare-to-win protocol
(Table~\ref{tab:app-declare}).

\subsection{AeroTask: Toward More Demanding Goal Reasoning}
\label{sec:exp-aerotask}

\paragraph{Task-grounded goals.}
AeroTask asks agents to infer suitable locations from operational
requirements, such as water access for a fire engine or a helicopter
landing site. It contains 696 tasks over 651 overhead-image windows,
spanning 13 application categories and eight target land-cover families.
Imagery comes primarily from Chesapeake NAIP surveys,
supplemented by MM-GAG~\citep{sarkar2024gomaa} and
SwissView~\citep{mi2025geoexplorer}; evaluation uses the same $5\times5$, $B=10$ setting.

\paragraph{Agentic dataset construction.}
Our agentic workflow combines geospatial products, external visual tools, and
VLM generation and verification. In the main NAIP branch, expert knowledge
encoded in land-cover mappings and sampling rules guides screening with
NLCD maps~\citep{usgs2023nlcd2021}, avoiding costly segmentation and VLM
inference on rejected regions. Because map labels can differ from observable
image content, SegEarth-OV~\citep{li2025segearth} measures target coverage
on the acquired imagery, and Qwen3-VL-32B-Instruct-AWQ~\citep{bai2025qwen3}
confirms visibility.
The same VLM generates purpose instructions and iteratively refines them
through rule-based and visual checks, retaining tasks that pass blind
localization and selected-rival ambiguity checks.
In a human audit of 100 tasks sampled by target category, a majority
of three annotators finds that exactly one of the 25 cells fits the
instruction and that it is the target for 86\% of tasks (Fleiss'
$\kappa=0.78$). Gemini~3.1~Pro, which took no part in construction,
repeats the blind-localization check on all 696 tasks and selects the
target for 83.6\%.
Figure~\ref{fig:aerotask-distribution} in
Appendix~\ref{app:aerotask-construction} summarizes the construction workflow,
application distribution, and text-goal record counts relative to MM-GAG.

\paragraph{Evaluation and results.}
With task-hard language goals and the tool off, AeroEVA reaches 55.4\%
Avg over $C3$--$C6$, above GOMAA-Geo (43.8\%) and GeoExplorer (41.0\%;
Table~\ref{tab:aerotask}). It leads at $C4$--$C6$, while GeoExplorer
leads at $C3$.
Appendices~\ref{app:eval-protocol}--\ref{app:aerotask-construction}
give sampling, acceptance checks, and generator and judge settings;
Table~\ref{tab:app-scenarios} reports scenario results.

%% file: sections/conclusion.tex
\section{Conclusion}
\label{sec:conclusion}

We introduced AeroEVA, a VLM agent for embodied aerial search. Three
findings stand out. First, the nearest patches of the next view are the most
action-sensitive prediction target, and joint supervision keeps action
information decodable at the final decoder layer, unlike action SFT. Second,
visual prediction alone does not improve search; it pays off when combined
with textual transition targets and verifier evidence. Third, RL improves
goal-adjacency judgment and makes the policy follow misleading verifier scores
less often. Without retraining, the policy transfers across regions, goal
modalities including AeroTask's task-grounded language goals, appearance
changes, and finer grids. Together, these results support unifying world
modeling and VLM policy learning: a single spatial predictor can serve as both
a training signal for the policy and evidence for its decisions.

%% file: sections/ai_use_statement.tex
\subsection*{AI use statement}

In this work, we used generative AI tools to assist with implementing
parts of the method and data-processing pipeline, interpreting
experimental results, and preparing the manuscript. We also used these
tools for feedback on methodology and experimental design. For AeroTask,
we used Qwen3-VL-32B-Instruct-AWQ to generate, refine, and screen synthetic
task instructions; the same model served as both generator and judge,
as described in Appendix~\ref{app:aerotask-construction}.
To check the tasks independently of the generator, we used
Gemini~3.1~Pro. Additional uses
included writing and debugging code, formatting tables, and revising
text for clarity and conciseness. We reviewed all AI-assisted work.
AI-assisted implementations were run and tested by the authors, and
suggested interpretations were checked against the experimental
results. The authors take responsibility for the final content of
this work, including its text, claims, code, and other artifacts
produced with the assistance of generative AI.

\subsection*{Reproducibility statement}

The model architecture, visual prediction and textual transition
objectives, and policy learning procedure are described in
Section~\ref{sec:method}. The construction of AeroTask, including
scenario definitions, is detailed in
Section~\ref{sec:exp-aerotask} and
Appendix~\ref{app:aerotask-construction}. Evaluation protocols, including the
observation and action spaces, search budgets, and success criteria,
are specified in Section~\ref{sec:experiments}. Additional implementation
details, training hyperparameters, and predictor-tool configurations
are provided in Appendix~\ref{app:method}.
Code, model weights, and the dataset are released at {\urlstyle{same}\url{https://humblegamer.github.io/aeroeva/}}.

%% file: sections/appendix_results.tex
\section{Additional Results}
\label{sec:app-results}

\subsection{Baseline Implementations and Result Sources}
\label{app:baseline-details}

Unless otherwise indicated, baseline results throughout the main text and
appendix use our reimplementations trained on MASA with $C3$--$C6$
initializations. Tables~\ref{tab:main} and~\ref{tab:masa10} explicitly
distinguish retrained runs from published results or released checkpoints.

\paragraph{Architectures and checkpoints.}
GOMAA-Geo and GeoExplorer combine Sat2Cap features with Falcon-7B
actor--critic policies~\citep{sarkar2024gomaa,mi2025geoexplorer}.
We use our retrained checkpoints for all transfer experiments. On MASA,
we also evaluate the released GOMAA-Geo checkpoint and our reproduction
of GeoExplorer under its original training protocol.
DINO-WM~\citep{zhou2025dino} learns dynamics over frozen DINOv3 patch
features on the same scenes and plans exhaustively over three steps.
GeoExplorer-Qwen reimplements GeoExplorer's method with
Qwen3-VL-4B~\citep{bai2025qwen3}, following the original paper.
AeroEVA (SFT) jointly learns actions and visual/textual
transitions; AeroEVA (SFT + GRPO) adds RL. Both use prediction-tool
evidence during search when available; training details are in
Appendices~\ref{app:sft-recipe} and~\ref{app:rl-recipe}.

\paragraph{Published MASA results.}
Rows marked $\ast$ in Table~\ref{tab:main} report Random,
PPO~\citep{schulman2017proximal}, AiRLoc~\citep{pirinen2022aerial}, and
Decision Transformer (DiT)~\citep{chen2021decision} from
GeoExplorer's published MASA test comparison, which attributes these
baselines to GOMAA-Geo; we recompute averages from the per-distance values.
These scores use the same test scenes with different sampled episodes.
All unmarked rows report our MASA test evaluations, including GOMAA-Geo
and GeoExplorer under both the original and $C3$--$C6$ training protocols.
The zero-shot block includes Qwen3-VL-4B and GPT-5.4-mini.

\subsection{Evaluation Protocols and Distance Coverage}
\label{app:eval-protocol}

\paragraph{MASA splits and episode sampling.}
We follow the distance-stratified evaluation of GOMAA-Geo and
GeoExplorer~\citep{sarkar2024gomaa,mi2025geoexplorer} on non-overlapping
$5\times5$ grids, with four cardinal actions and a ten-move budget.
The training pool comprises 831 scenes, disjoint from the 178 validation
and 179 test scenes. Training episodes are initialized with
$C\sim\mathcal{U}\{3,\dots,6\}$; this restriction applies to initial
distance, not every intermediate state visited in a rollout.
We select policy checkpoints on in-distribution validation episodes.
Thus, $C7$--$C8$ initializations are held out from training and checkpoint
selection. Our $C4$--$C8$ validation analyses use five start--goal pairs
per scene at each distance: 890 episodes per distance and 4{,}450 in total.
Our evaluations in Table~\ref{tab:main} use 4{,}475 fixed
test episodes, with five pairs per scene at each of the same distances.

\paragraph{Geometric coverage.}
A $5\times5$ grid admits 136, 120, 80, 40, 16, and four ordered
start--goal pairs at $C3$--$C8$, respectively.
The limited geometric coverage at $C7$--$C8$ motivates reporting the
$C4$--$C6$ mean alongside the full-range Avg.

\paragraph{Transfer with aerial-image goals.}
All policies evaluated in our transfer runs are trained on MASA with
aerial-image goals and evaluated without adaptation. Unless otherwise
stated, transfer uses $5\times5$ grids and $B=10$.
SwissView100 contains 100 scenes and 500 episodes per distance;
MM-GAG contains 65 areas and 325 episodes per distance on stitched aerial
grids; and the xBD test set contains 800 areas and 4{,}000 episodes per
distance. The xBD pre-disaster setting uses pre-disaster observations and
goals; xBD-disaster (cross-time search) pairs post-disaster observations with a
pre-disaster goal. AeroEVA uses the same checkpoint throughout,
with foresight evidence for aerial-image goals and the tool off for
ground-level-image and text goals.
Table~\ref{tab:app-crossdata} gives per-distance aerial-image results.
Table~\ref{tab:app-transfer-ablation} isolates both components on
MASA test and the three aerial-goal transfer sets.

\paragraph{MM-GAG cross-modal goals.}
Following GOMAA-Geo~\citep{sarkar2024gomaa}, we extract a $5\times5$
window of individual $256\times256$-pixel tiles from each area's
$11\times11$ tile grid, placing the tile associated with the ground
photograph at the sampled goal cell. This tile is central in the original
grid, but its position varies across episode windows. The start--goal pairs match the
aerial-image evaluation. AeroEVA
receives the photograph in place of the aerial goal patch; GOMAA-Geo and
GeoExplorer receive its CLIP image embedding in place of the goal's
Sat2Cap embedding. Text-goal evaluation uses the same window construction
with the caption replacing the photograph. Table~\ref{tab:app-mmgag-window}
also reports aerial-image goals under this window construction.

\paragraph{SwissViewMonuments.}
Following GeoExplorer~\citep{mi2025geoexplorer}, we use 15 landmarks,
each with one ground-level photograph and 25 shifted
$1500\times1500$-pixel aerial views that place the landmark in every
grid cell. The landmark's cell is the goal. One start is sampled per
view at each distance; views whose goal admits no start at that distance
are excluded, leaving 375, 360, 300, 180, and 60 episodes for $C4$--$C8$.
The goal interfaces are the same as for MM-GAG ground-level photographs.
Ground photographs are rotated according to EXIF orientation and downscaled
to at most 1{,}008 pixels on the long side; GeoExplorer's pipeline passes
the original files to CLIP.
Table~\ref{tab:app-svm} reports the per-distance results.
SwissView aerial imagery in Figures~\ref{fig:aerotask-teaser},
\ref{fig:method}, \ref{fig:aerotask-task-examples}(b),
\ref{fig:qual-swissview}, and~\ref{fig:qual-svm} is \textcopyright~swisstopo.

\paragraph{Larger MASA grids.}
For Table~\ref{tab:masa10}, we re-tile MASA validation scenes into
$10\times10$ grids with 150-pixel cells and evaluate 890 fixed episodes
per distance at $C14$--$C18$, with $B=20$.
These distances admit 140, 80, 40, 16, and four ordered start--goal
configurations, respectively; AeroEVA's $C14$--$C16$ mean is 62.0\%.
The published retrained rows come from GeoExplorer's supplementary
Table~S6~\citep{mi2025geoexplorer}; our budget and episode specification
apply only to the transfer rows.

\paragraph{AeroTask.}
The main NAIP acquisition branch uses $1500\times1500\,\mathrm{m}$ windows
at $1\,\mathrm{m}$ resolution, yielding $300\,\mathrm{m}$ cells.
Evaluation uses 4{,}136 instances with equally represented start--goal
geometries across the $C3$--$C6$ range, task-hard language goals, and
AeroEVA's tool off. Each instance uses a $5\times5$ grid and $B=10$.
The reported Avg is the mean of the four per-distance success rates.
Table~\ref{tab:app-scenarios} additionally breaks down application scenarios.

\subsection{AeroTask Construction Details}
\label{app:aerotask-construction}

\input{figures/aerotask_distribution}

\paragraph{Counting conventions.}
The 696-task release contains 428 training and 268 evaluation records.
Figure~\ref{fig:aerotask-distribution} uses the reported MM-GAG count of 73;
the available caption release contains 65 records. Counts refer to goal
records rather than resampled navigation instances. The figure groups four
structural and four storm-related timber assessments under damage assessment
based on instruction review; Table~\ref{tab:app-scenarios} uses the original
released category labels.

\paragraph{Scene proposal.}
The agentic workflow combines geospatial products, an external segmentation
tool, and VLM reasoning. In the main NAIP acquisition branch, expert knowledge
is encoded as manually specified mappings from NLCD land-cover
classes~\citep{usgs2023nlcd2021} to target families and class-specific sampling
rules. For example, forest classes guide tree-cover sampling, while medium-
and high-intensity developed classes propose building scenes. The sampler
uses coverage floors and relative dominance to identify candidate windows;
developed-area fractions additionally support sampling built-up scenes.
These inexpensive operations on cached, $30\,\mathrm{m}$ land-cover maps
precede high-resolution image acquisition, segmentation, and VLM inference,
avoiding those downstream costs for rejected regions.

\paragraph{Target verification.}
Map resolution and acquisition date can differ from those of the search
imagery, so map labels serve as proposal priors rather than target annotations.
Targets are instead derived from the acquired imagery using
SegEarth-OV~\citep{li2025segearth}, an external open-vocabulary segmentation
tool with a fixed nine-class vocabulary. A candidate's target-class coverage
must meet a class-specific floor and exceed twice the coverage of every
competing cell. Qwen3-VL-32B-Instruct-AWQ then confirms that the target class
is visible in the imagery used for search.

\paragraph{Instruction generation and filtering.}
For each retained target, the VLM generates a purpose instruction from a task
domain associated with its land-cover class. Programmatic rules enforce text
constraints; VLM checks assess target fit, blind localization among all 25
cells, and ambiguity against selected rival cells. This feedback guides
instruction revision and filtering. The released subset retains tasks whose
purpose instruction ranks the intended target first and passes the
selected-rival ambiguity check. Qwen3-VL-32B-Instruct-AWQ both generates and
judges the texts, so we also validate the tasks independently of it.
Three trained annotators labeled 100 AeroTask tasks, a random sample
stratified by target category, marking whether exactly one of the 25 cells
satisfies the instruction and, if so, which one. Gemini~3.1~Pro, which
neither wrote nor selected any task, repeated the blind-localization check
on all 696 released tasks. Section~\ref{sec:exp-aerotask} reports the
results.

\paragraph{Aligned instruction variants.}
Each task retains \emph{natural}, \emph{task}, and \emph{task-hard} texts:
an appearance description, a job with an appearance description, and a job
with site requirements, respectively. Evaluation uses \emph{task-hard},
which asks the searcher to infer a suitable place from its purpose and
requirements. The quantitative \emph{spec} records the segmentation-derived
predicate for analysis and is never provided as an agent instruction.

\paragraph{Task examples.}
Figure~\ref{fig:aerotask-task-examples} expands the application examples
in Figure~\ref{fig:aerotask-teaser} with nine tasks from the released corpus,
including emergency staging, delivery, field basing, land reclamation,
event planning, crop treatment, water sampling, damage assessment, and
parking surveys. Each example shows the complete \emph{task-hard}
instruction together with the corresponding scene and target crop.

\input{figures/aerotask_task_examples}

\subsection{Additional Navigation Results}
\label{app:additional-nav-results}

Unless marked as published references, the navigation tables below use
single checkpoints and frozen evaluation episodes, with 890 episodes per
distance for MASA validation. Avg covers $C4$--$C8$ unless otherwise
specified; AeroTask uses $C3$--$C6$. The $C4$--$C6$ mean excludes the two
held-out initial-distance buckets with the least geometric coverage.

Table~\ref{tab:app-sampling} repeats the MASA validation evaluation with sampled actions. AeroEVA samples at temperature 1.0 with top-$p$ 1; GOMAA-Geo and GeoExplorer draw each move from their wall-masked action distributions. All runs use the same 4{,}450 frozen episodes, so the spread reflects decoding alone. Sampling lowers Avg by 1.4 points for AeroEVA and by 2.8 and 1.7 points for GOMAA-Geo and GeoExplorer (differences of unrounded means), and the standard deviation of Avg across runs is at most 0.6 points. Paired per episode over $C4$--$C8$, AeroEVA with the tool exceeds GOMAA-Geo by $21.6\pm0.6$ points and GeoExplorer by $33.6\pm0.6$ points under sampling (mean $\pm$ standard error over episodes; sampled success counted as the frequency over the four runs), compared with $20.3\pm0.8$ and $33.2\pm0.9$ under greedy decoding. The Qwen3-VL GeoExplorer and DINO-WM are not included in this evaluation.

\begin{table}[ht]
\caption{\textbf{Testing sensitivity to greedy versus sampled decoding.}
MASA validation success (\%); sampled rows report mean $\pm$ standard
deviation over four runs on the same episodes.}
\label{tab:app-sampling}
\begin{center}
\footnotesize
\setlength{\tabcolsep}{3pt}
\resizebox{\textwidth}{!}{%
\begin{tabular}{@{}l l ccccc c c@{}}
\toprule
Method & Decoding & $C4$ & $C5$ & $C6$ & $C7$ & $C8$ & Avg & $C4$--$6$ \\
\midrule
\multirow{2}{*}{AeroEVA} & greedy & 75.2 & 77.8 & 92.4 & 90.9 & 88.3 & 84.9 & 81.8 \\
 & sampled & $73.8\pm0.7$ & $75.4\pm1.1$ & $91.5\pm1.5$ & $89.6\pm0.7$ & $87.3\pm0.4$ & $83.5\pm0.5$ & $80.2\pm0.7$ \\
\midrule
\multirow{2}{*}{GOMAA-Geo} & greedy & 40.6 & 49.6 & 73.5 & 80.6 & 79.0 & 64.6 & 54.5 \\
 & sampled & $38.6\pm1.0$ & $47.6\pm1.3$ & $69.2\pm1.4$ & $76.4\pm0.9$ & $77.5\pm1.1$ & $61.9\pm0.6$ & $51.8\pm0.7$ \\
\multirow{2}{*}{GeoExplorer} & greedy & 41.6 & 46.2 & 54.3 & 61.6 & 54.7 & 51.7 & 47.3 \\
 & sampled & $41.5\pm1.7$ & $45.4\pm1.1$ & $54.8\pm1.1$ & $58.6\pm0.6$ & $49.4\pm1.1$ & $49.9\pm0.4$ & $47.2\pm0.4$ \\
\bottomrule
\end{tabular}}
\end{center}
\end{table}

Table~\ref{tab:app-sampling} varies decoding only.
Table~\ref{tab:app-training-seeds} varies training: it reports three
training seeds of the final recipe and of the same-backbone GRPO
baseline in Table~\ref{tab:transition_ablation} on MASA test.
AeroEVA and the baseline show similar run-to-run variation under GRPO
training, with standard deviations of 1.0 vs.\ 1.8 on $C4$--$C8$ and
2.6 vs.\ 2.3 on $C4$--$C6$, and the gap between them (8.5 points on
$C4$--$C8$ and 18.7 on $C4$--$C6$) is much larger than this variation.

\begin{table}[!htbp]
\caption{\textbf{Training-seed variance.} MASA test success (\%) of three
GRPO training runs per method; mean $\pm$ standard deviation over runs.}
\label{tab:app-training-seeds}
\begin{center}
\small
\begin{tabular}{@{}llcccc@{}}
\toprule
Method & Range & Run 1 & Run 2 & Run 3 & Mean $\pm$ std \\
\midrule
AeroEVA & $C4$--$C8$ & 86.1 & 84.3 & 84.6 & $85.0\pm1.0$ \\
GRPO (cold start) & $C4$--$C8$ & 74.9 & 76.3 & 78.4 & $76.5\pm1.8$ \\
\midrule
AeroEVA & $C4$--$C6$ & 82.4 & 80.5 & 77.3 & $80.1\pm2.6$ \\
GRPO (cold start) & $C4$--$C6$ & 59.6 & 60.5 & 64.0 & $61.4\pm2.3$ \\
\bottomrule
\end{tabular}
\end{center}
\end{table}

Table~\ref{tab:app-crossdata} expands Tables~\ref{tab:generalization}
and~\ref{tab:xbd-disaster} under the protocols in
Appendix~\ref{app:eval-protocol}. The published MM-GAG rows ($\ast$) come
from Table~2 of GeoExplorer~\citep{mi2025geoexplorer}, which attributes
them to GOMAA-Geo~\citep{sarkar2024gomaa}; they use the source's episodes,
with percentages and averages computed from its reported scores.
The released GOMAA-Geo checkpoint is evaluated on SwissView100 only.
Cold-start GRPO (think then answer) is a GRPO variant from base
Qwen3-VL-4B with free-text reasoning, in which the policy writes
\texttt{<think>}\ldots\texttt{</think><answer>}action\texttt{</answer>}
at each step under a system prompt with three fixed few-shot examples.
As motivated in Section~\ref{sec:exp-setup} and
Appendix~\ref{app:eval-protocol}, $C7$ and $C8$ admit only 16 and four
start--goal geometries on a $5\times5$ grid, so success there can reflect
geometry-specific strategies rather than goal-directed search; the cold start
indeed reaches 100.0 at $C7$ and $C8$ on all three sets
(Tables~\ref{tab:app-crossdata} and~\ref{tab:app-mmgag-window}), which puts
it ahead of AeroEVA in the $C4$--$C8$ average on SwissView100 and
xBD-disaster, whereas AeroEVA leads at $C4$--$C6$ on every set.

\begin{table}[ht]
\caption{\textbf{Testing geographic and temporal transfer with aerial-image goals.}
Per-distance success (\%) with aerial-image goals.
$\ast$: published result.}
\label{tab:app-crossdata}
\begin{center}
\small
\setlength{\tabcolsep}{4pt}
\resizebox{\textwidth}{!}{%
\begin{tabular}{@{}l l ccccc c c@{}}
\toprule
Protocol & Method & $C4$ & $C5$ & $C6$ & $C7$ & $C8$ & Avg & $C4$--$6$ \\
\midrule
\multirow{6}{*}{SwissView100}
 & GOMAA-Geo (released) & 42.0 & 50.2 & 67.8 & 74.6 & 68.8 & 60.7 & 53.3 \\
 & GOMAA-Geo & 38.4 & 46.0 & 64.6 & 74.0 & 63.4 & 57.3 & 49.7 \\
 & GeoExplorer & 41.0 & 41.4 & 47.6 & 44.4 & 35.6 & 42.0 & 43.3 \\
 & DINO-WM & 20.6 & 14.2 & 10.2 & 4.0 & 5.2 & 10.8 & 15.0 \\
 & \makebox[91.74486pt][l]{\shortstack[l]{Cold-start GRPO\\(think then answer)}} & 47.0 & 56.2 & 86.6 & 100.0 & 100.0 & 78.0 & 63.3 \\
\rowcolor[HTML]{EAF0FF}
 & AeroEVA & 60.4 & 70.0 & 83.8 & 86.6 & 75.4 & 75.2 & 71.4 \\
\midrule
\multirow{8}{*}{MM-GAG aerial}
 & Random$^{\ast}$ & 14.12 & 5.84 & 6.40 & 2.47 & 2.36 & 6.24 & 8.79 \\
 & PPO$^{\ast}$ & 14.89 & 18.54 & 18.79 & 21.76 & 24.32 & 19.66 & 17.41 \\
 & AiRLoc$^{\ast}$ & 17.45 & 16.89 & 20.19 & 21.56 & 22.90 & 19.80 & 18.18 \\
 & DiT$^{\ast}$ & 20.23 & 28.56 & 35.16 & 41.90 & 44.23 & 34.02 & 27.98 \\
 & GOMAA-Geo & 39.7 & 46.2 & 68.0 & 76.6 & 79.1 & 61.9 & 51.3 \\
 & GeoExplorer & 40.9 & 39.7 & 45.8 & 45.2 & 32.0 & 40.7 & 42.2 \\
 & DINO-WM & 41.5 & 32.3 & 28.6 & 14.5 & 19.7 & 27.3 & 34.2 \\
\rowcolor[HTML]{EAF0FF}
 & AeroEVA & 66.8 & 76.0 & 88.3 & 88.6 & 88.0 & 81.5 & 77.0 \\
\midrule
\multirow{4}{*}{xBD pre-disaster}
 & GOMAA-Geo & 38.4 & 46.9 & 67.6 & 75.1 & 73.5 & 60.3 & 51.0 \\
 & GeoExplorer & 39.5 & 41.4 & 49.9 & 47.2 & 37.0 & 43.0 & 43.6 \\
 & DINO-WM & 30.1 & 20.2 & 17.5 & 11.5 & 10.2 & 17.9 & 22.6 \\
\rowcolor[HTML]{EAF0FF}
 & AeroEVA & 63.6 & 70.0 & 86.0 & 88.5 & 78.4 & 77.3 & 73.2 \\
\midrule
\multirow{5}{*}{xBD-disaster}
 & GOMAA-Geo & 37.0 & 47.4 & 67.3 & 75.8 & 77.9 & 61.1 & 50.6 \\
 & GeoExplorer & 40.9 & 41.0 & 50.2 & 49.5 & 38.8 & 44.1 & 44.1 \\
 & DINO-WM & 31.2 & 21.2 & 19.2 & 11.8 & 10.2 & 18.7 & 23.9 \\
 & \shortstack[l]{Cold-start GRPO\\(think then answer)} & 43.8 & 55.9 & 87.1 & 100.0 & 100.0 & 77.3 & 62.3 \\
\rowcolor[HTML]{EAF0FF}
 & AeroEVA & 57.4 & 66.4 & 82.5 & 83.7 & 73.2 & 72.6 & 68.8 \\
\bottomrule
\end{tabular}}
\end{center}
\end{table}

Table~\ref{tab:app-mmgag-window} uses the window construction in
Appendix~\ref{app:eval-protocol}; its aerial-goal results are not directly
comparable with the stitched protocol in Table~\ref{tab:app-crossdata}.

\begin{table}[!htbp]
\caption{\textbf{Testing goal-modality transfer on MM-GAG.}
Success (\%); Avg: $C4$--$C8$ mean.
Aerial/Ground/Text denote aerial-image, ground-view, and text goals.
All rows use matched window episodes; the tool is off for Ground/Text.}
\label{tab:app-mmgag-window}
\centering
\small
\setlength{\tabcolsep}{4pt}
\begin{tabularx}{\linewidth}{@{}l p{0.18\linewidth} *{7}{>{\centering\arraybackslash}X}@{}}
\toprule
Goal & Method & $C4$ & $C5$ & $C6$ & $C7$ & $C8$ & Avg & $C4$--$C6$ \\
\midrule
\multirow{4}{*}{Aerial}
 & GOMAA-Geo & 40.9 & 41.5 & 70.8 & 74.8 & 74.2 & 60.4 & 51.1 \\
 & GeoExplorer & 40.0 & 41.5 & 48.6 & 48.0 & 42.2 & 44.1 & 43.4 \\
 & \raggedright Cold-start GRPO (think then answer) & 46.2 & 56.9 & 84.6 & 100.0 & 100.0 & 77.5 & 62.6 \\
\rowcolor[HTML]{EAF0FF}
 & AeroEVA & 72.6 & 74.8 & 92.9 & 94.5 & 92.0 & 85.4 & 80.1 \\
\midrule
\multirow{3}{*}{Ground}
 & GOMAA-Geo & 37.8 & 43.7 & 62.5 & 68.9 & 66.2 & 55.8 & 48.0 \\
 & GeoExplorer & 36.6 & 44.3 & 43.7 & 44.3 & 32.0 & 40.2 & 41.5 \\
\rowcolor[HTML]{EAF0FF}
 & AeroEVA & 50.5 & 59.7 & 84.0 & 91.4 & 88.6 & 74.8 & 64.7 \\
\midrule
\multirow{3}{*}{Text}
 & GOMAA-Geo & 40.3 & 43.1 & 67.4 & 80.0 & 71.4 & 60.4 & 50.3 \\
 & GeoExplorer & 38.5 & 47.7 & 51.1 & 48.9 & 39.1 & 45.0 & 45.7 \\
\rowcolor[HTML]{EAF0FF}
 & AeroEVA & 52.0 & 61.2 & 84.3 & 84.9 & 65.5 & 69.6 & 65.8 \\
\bottomrule
\end{tabularx}
\end{table}

Table~\ref{tab:app-svm} expands the SwissViewMonuments column of
Table~\ref{tab:generalization} under Appendix~\ref{app:eval-protocol}.
Views of each landmark overlap and share a goal photograph, leaving
15 independent areas. Published rows ($\ast$) follow the same sampling
rule but use different episodes; their averages are computed from the
reported per-distance scores.

\begin{table}[ht]
\caption{\textbf{Testing cross-view transfer with ground-photo goals.}
SwissViewMonuments success (\%); 375/360/300/180/60 episodes for $C4$--$C8$.
$\ast$: published in Table~4 of GeoExplorer~\citep{mi2025geoexplorer}.}
\label{tab:app-svm}
\begin{center}
\small
\setlength{\tabcolsep}{4pt}
\begin{tabular}{@{}l ccccc c c@{}}
\toprule
Method & $C4$ & $C5$ & $C6$ & $C7$ & $C8$ & Avg & $C4$--$6$ \\
\midrule
GOMAA-Geo$^{\ast}$ & 41.1 & 38.3 & 63.7 & 77.2 & 75.0 & 59.1 & 47.7 \\
GeoExplorer$^{\ast}$ & 41.6 & 51.7 & 77.3 & 87.8 & 78.3 & 67.3 & 56.9 \\
\midrule
GOMAA-Geo & 39.5 & 42.8 & 63.0 & 65.0 & 58.3 & 53.7 & 48.4 \\
GeoExplorer & 35.7 & 36.4 & 43.0 & 42.8 & 30.0 & 37.6 & 38.4 \\
\rowcolor[HTML]{EAF0FF}
AeroEVA & \textbf{48.0} & \textbf{57.8} & \textbf{85.3} & \textbf{94.4} & \textbf{81.7} & \textbf{73.4} & \textbf{63.7} \\
\bottomrule
\end{tabular}
\end{center}
\end{table}

\subsection{Additional Ablations}
\label{app:additional-ablations}

Table~\ref{tab:transition_ablation} adds verifier score inputs and
goal-adjacency supervision together as +tool.
Table~\ref{tab:app-score-adjacency} separates them in joint
action--transition SFT. The gain comes from the decision-time verifier scores, not
from the adjacency supervision, which does not raise success. We keep the
adjacency supervision for interpretability, since it teaches the model to
state whether the goal is nearby (e.g., so that a human operator can take
over for fine-grained search).

\begin{table}[!htbp]
\caption{\textbf{Verifier scores versus goal-adjacency supervision.}
Joint action--transition SFT, MASA validation success (\%); Avg.: mean over
$C3$--$C6$.}
\label{tab:app-score-adjacency}
\begin{center}
\small
\begin{tabular}{@{}lccccc@{}}
\toprule
Variant & $C3$ & $C4$ & $C5$ & $C6$ & Avg. \\
\midrule
Neither & 23.8 & 31.2 & 35.5 & 54.6 & 36.3 \\
Adjacency supervision only & 22.2 & 28.4 & 34.5 & 49.1 & 33.6 \\
Verification scores only & 46.2 & 54.3 & 67.6 & 79.2 & 61.8 \\
Both & 44.0 & 53.8 & 63.6 & 77.8 & 59.8 \\
\bottomrule
\end{tabular}
\end{center}
\end{table}

Table~\ref{tab:app-transfer-ablation} compares AeroEVA with two variants
on MASA test and the three transfer sets (MM-GAG aerial under the window
protocol): \emph{w/o tool} removes the verifier scores from the same
checkpoint at test time, and \emph{w/o latent prediction loss} trains the
policy without the visual-latent prediction loss while keeping the same
verifier. Removing either component lowers $C4$--$C8$ success on every set
(by 1.8--16.1 and 6.0--11.1 points), so both latent prediction and tool use
contribute to the transfer gain, while both variants still stay above
the best prior method retrained under our protocol.

\begin{table}[!htbp]
\caption{\textbf{Isolating tool use and latent prediction in transfer.}
Success (\%) with aerial-image goals; cells: $C4$--$C8$ / $C4$--$C6$.}
\label{tab:app-transfer-ablation}
\begin{center}
\small
\begin{tabular}{@{}lcccc@{}}
\toprule
Dataset & AeroEVA & w/o tool & w/o latent prediction loss & Best prior method \\
\midrule
MASA test & 86.1 / 82.4 & 70.8 / 64.8 & 80.1 / 82.4 & 65.0 / 54.3 \\
SwissView100 & 75.2 / 71.4 & 70.4 / 65.0 & 67.2 / 67.5 & 57.3 / 49.7 \\
MM-GAG aerial & 85.4 / 80.1 & 69.3 / 64.3 & 74.3 / 76.7 & 60.4 / 51.1 \\
xBD-disaster & 72.6 / 68.8 & 70.8 / 64.2 & 64.6 / 64.5 & 61.1 / 50.6 \\
\bottomrule
\end{tabular}
\end{center}
\end{table}

On text and ground-photo goals, the models mainly exhibit generic search
behavior rather than goal grounding: swapping in another task's goal from the
same dataset leads to only limited changes in every method's performance on
AeroTask and MM-GAG (Table~\ref{tab:app-goal-swap}). On MASA, by contrast, where goals are aerial images in both training
and test, the models learn goal-guided search to different degrees, and their
success drops by different amounts when the goal comes from another scene.
Under the standard AGL protocol, these results show transfer of search
behavior across goal modalities rather than cross-modal goal grounding.

Since the standard step-on-goal protocol, which we also follow, never
requires recognizing the goal, we further test goal grounding with a
declare-to-win protocol, in which an episode succeeds only if the agent
outputs \texttt{submit} on the goal cell, a wrong submit ends it, and every
model is retrained for it. Evaluated under this protocol on MASA test
(Table~\ref{tab:app-declare}), AeroEVA learns to ground the goal, whereas the
prior models fail to do so even with the best of four reward designs per
baseline. We believe these experiments offer useful insight for future work,
suggesting that training on diverse goal modalities may strengthen goal grounding and that
evaluating under declare-to-win better reveals it.

\begin{table}[!htbp]
\caption{\textbf{Goal swap.} Success (\%) with the true goal $\rightarrow$
another task's goal from the same dataset.}
\label{tab:app-goal-swap}
\begin{center}
\small
\begin{tabular}{@{}lccc@{}}
\toprule
Dataset & \shortstack{AeroEVA,\\true $\rightarrow$ swapped} & \shortstack{GOMAA-Geo,\\true $\rightarrow$ swapped} & \shortstack{GeoExplorer,\\true $\rightarrow$ swapped} \\
\midrule
MASA test & 86.1 $\rightarrow$ 62.1 & 65.0 $\rightarrow$ 63.3 & 50.8 $\rightarrow$ 49.9 \\
AeroTask & 55.4 $\rightarrow$ 55.0 & 43.8 $\rightarrow$ 44.1 & 41.0 $\rightarrow$ 41.9 \\
MM-GAG text & 69.6 $\rightarrow$ 69.5 & 60.4 $\rightarrow$ 60.1 & 45.0 $\rightarrow$ 41.8 \\
MM-GAG ground photo & 74.8 $\rightarrow$ 75.0 & 55.8 $\rightarrow$ 56.4 & 40.2 $\rightarrow$ 38.7 \\
\bottomrule
\end{tabular}
\end{center}
\end{table}

\begingroup
\setlength{\parskip}{3pt}
\setlength{\floatsep}{8pt plus 2pt minus 2pt}
\setlength{\textfloatsep}{10pt plus 2pt minus 2pt}
\begin{table}[!htbp]
\setlength{\abovecaptionskip}{2pt}
\caption{\textbf{Declare-to-win on MASA test.} Success (\%).}
\label{tab:app-declare}
\centering\smallskip
\small
\begin{tabular}{@{}lccc@{}}
\toprule
Model & AeroEVA & GOMAA-Geo & GeoExplorer \\
\midrule
 & 82.0 & 6.5 & 2.6 \\
\bottomrule
\end{tabular}

\end{table}

\subsection{Additional Qualitative Examples}
\label{sec:app-qualitative}

Figures~\ref{fig:qual-supp-a} and~\ref{fig:qual-supp-b} extend
Figure~\ref{fig:qualitative} with further frozen validation episodes,
drawn with the same conventions. Roll-outs are sampled rather than
greedy so that the spread of each policy is visible: AeroEVA
decodes at temperature 1.0, GOMAA-Geo and GeoExplorer sample from
their wall-masked action distributions, and DINO-WM draws its first
action from a softmax over the standardized per-action scores of the
three-step exhaustive planner (temperature 0.5); the deterministic
planner used in the tables is the arg-min of the same scores. Three
roll-outs are shown per model.

\begin{figure}[t]
  \centering
  \includegraphics[width=\linewidth]{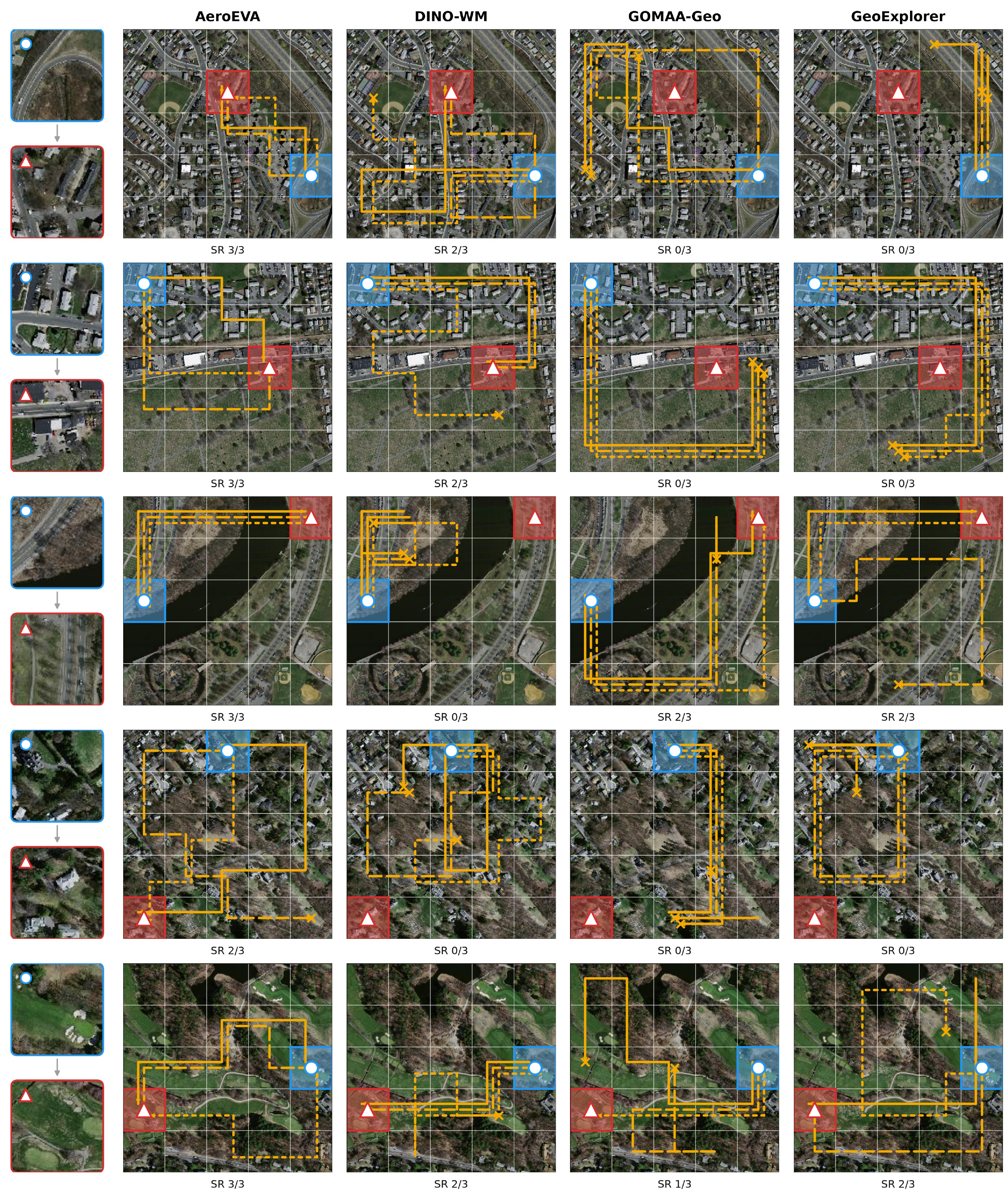}
  \setlength{\abovecaptionskip}{2pt}
\caption{\textbf{Additional successes across scene types.}
  Rows: suburban street grid ($C4$), dense residential blocks ($C5$), a
  river bend with a riverside park ($C6$), a wooded suburban scene
  ($C6$), and a golf course between woods ($C5$). AeroEVA reaches
  the goal in every roll-out but one. The reactive policies pass through
  goal-adjacent cells without stopping in the first two rows; in the
  third row, where the goal sits on the corner of the park, GOMAA-Geo
  and GeoExplorer each succeed in two of three roll-outs by following
  the border. DINO-WM is reliable only when the goal is a few steps
  away.}
  \label{fig:qual-supp-a}
\end{figure}

\begin{figure}[t]
  \centering
  \includegraphics[width=\linewidth]{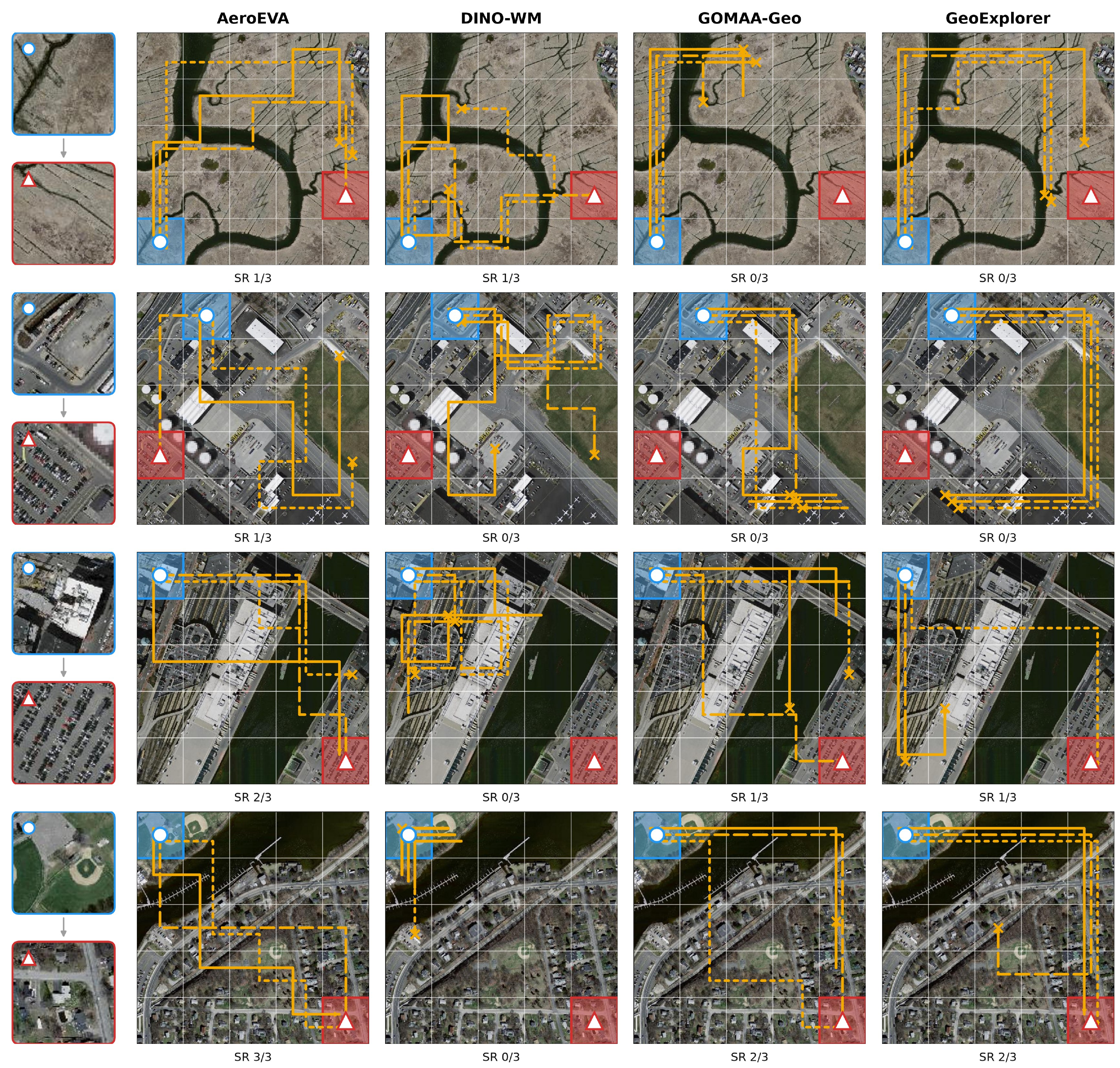}
  \setlength{\abovecaptionskip}{2pt}
\caption{\textbf{Failure cases and long-horizon planning.}
  \emph{Row 1} ($C5$): repetitive salt-marsh texture; the start and goal
  views are nearly indistinguishable, and only one AeroEVA roll-out
  succeeds. \emph{Row 2} ($C4$): an industrial yard whose goal is a
  parking lot next to storage tanks; every method but one AeroEVA
  roll-out fails. \emph{Rows 3--4} ($C8$, corner to corner): DINO-WM's
  three-step lookahead never leaves the start quadrant and oscillates
  among a few cells, while AeroEVA and the reactive policies cover
  the distance; in the last row the reactive policies succeed by walking
  the border, a geometry-specific shortcut at $C8$.}
  \label{fig:qual-supp-b}
\end{figure}

\paragraph{Cross-dataset examples.}
Figures~\ref{fig:qual-swissview}--\ref{fig:qual-aerotask} repeat the
protocol on the benchmarks of Sections~\ref{sec:exp-generalization}
and~\ref{sec:exp-aerotask}, with
the same sampled roll-outs (three per model). DINO-WM is shown only where
its world model applies, i.e. on aerial image goals; the ground-photo and
text-goal protocols compare AeroEVA with the two reactive policies.
\begin{figure}[t]
  \centering
  \includegraphics[width=\linewidth]{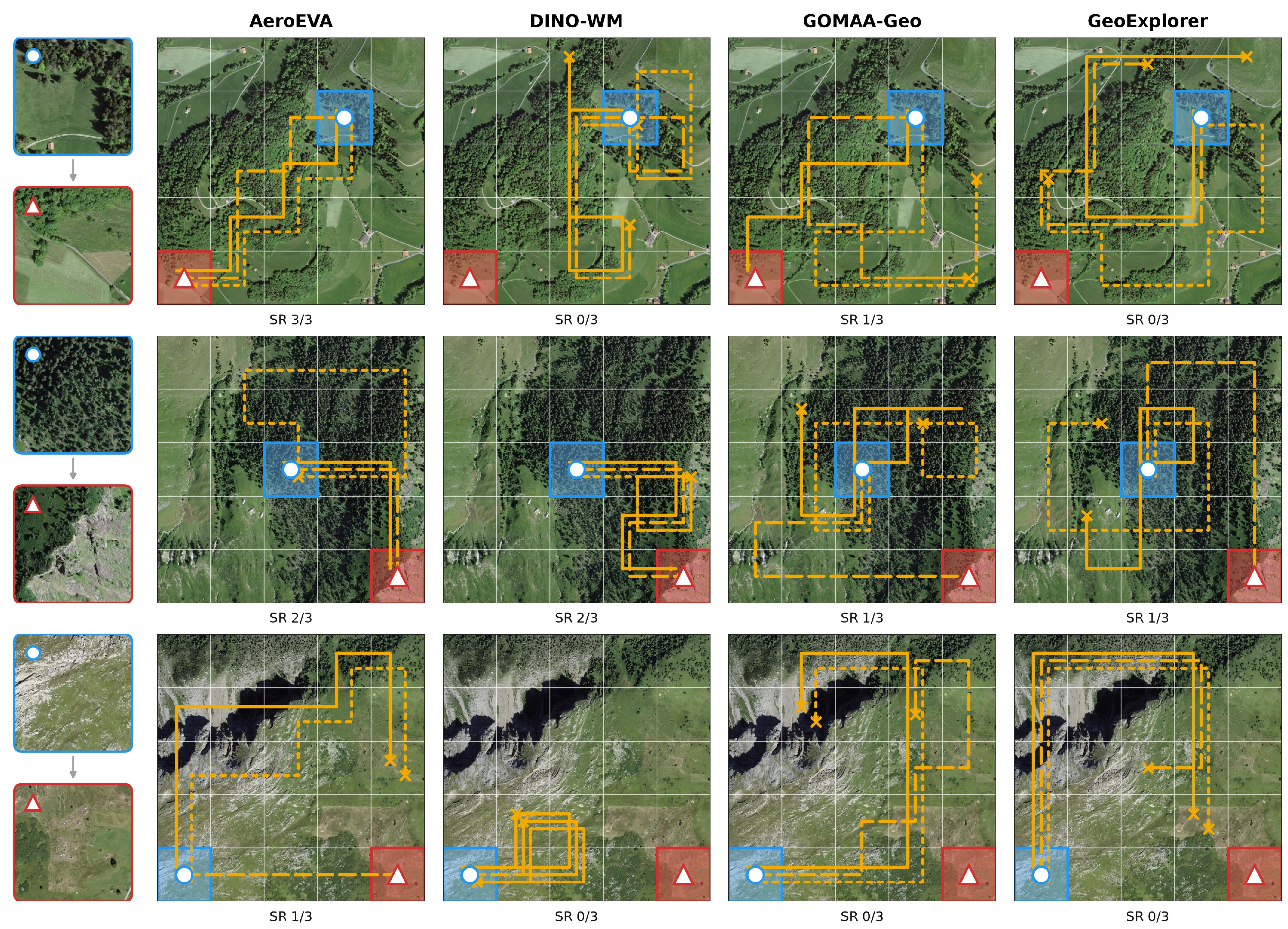}
  \setlength{\abovecaptionskip}{2pt}
\caption{\textbf{SwissView100, zero-shot transfer.} Alpine scenes unseen
  in training. \emph{Row 1} ($C6$, meadows and farm tracks): AeroEVA
  descends diagonally to the goal in every roll-out; DINO-WM circles near
  the start, GOMAA-Geo reaches the goal once, GeoExplorer sweeps the
  border. \emph{Row 2} ($C4$, forest with a rock outcrop as goal):
  DINO-WM and AeroEVA each succeed in two of three roll-outs;
  the reactive policies succeed once each. \emph{Row 3}
  ($C4$, scree slope): start and goal share the same rock texture along
  the bottom edge; only one AeroEVA roll-out reaches the goal.}
  \label{fig:qual-swissview}
\end{figure}
\begin{figure}[t]
  \centering
  \includegraphics[width=\linewidth]{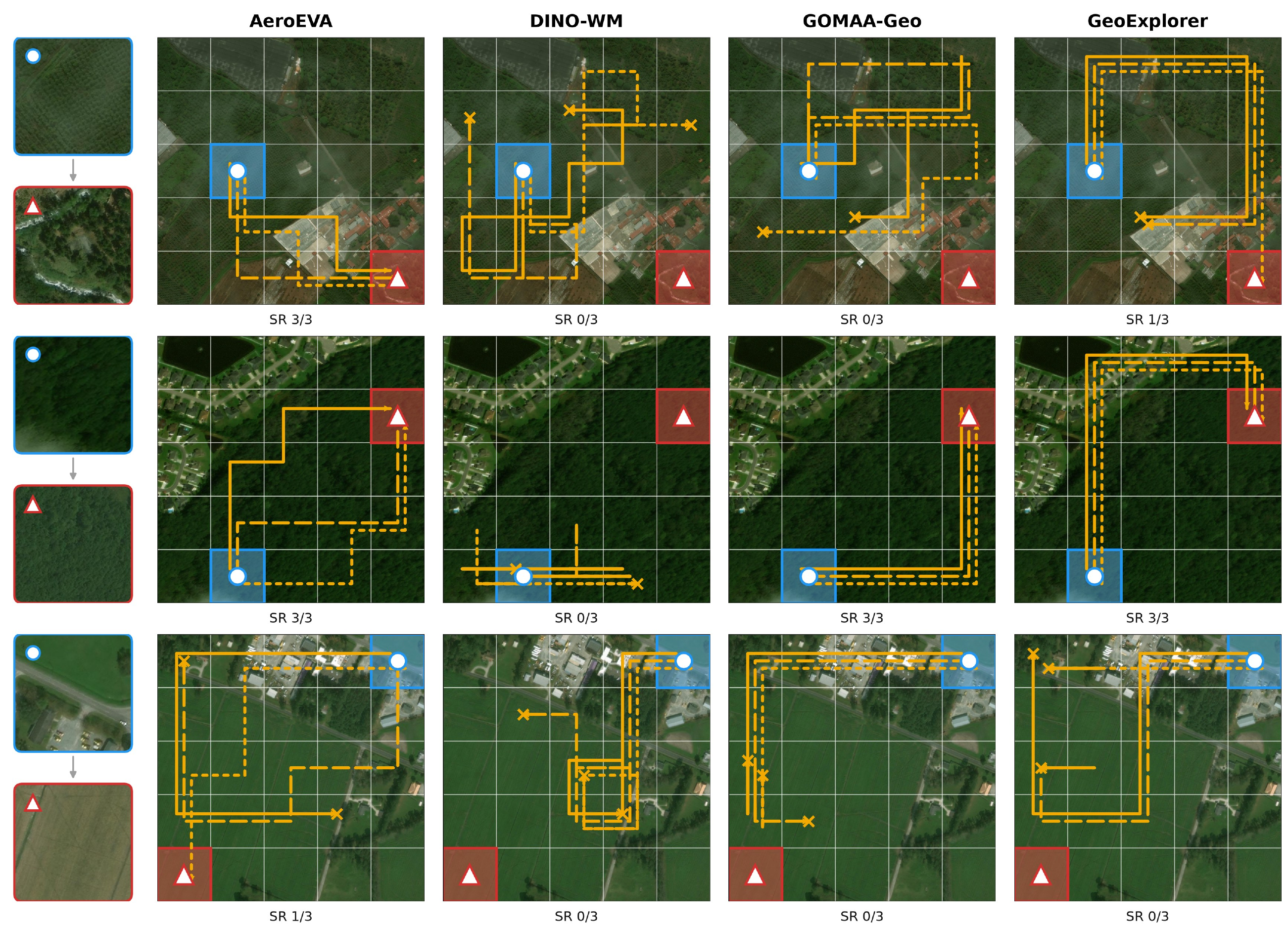}
  \setlength{\abovecaptionskip}{2pt}
\caption{\textbf{xBD cross-time.} The agent searches post-disaster
  imagery for a goal given as its pre-disaster view (red frame).
  \emph{Row 1} ($C5$): the goal region and the damaged buildings on the
  way look different from the goal image, yet AeroEVA reaches it in
  all roll-outs; GeoExplorer succeeds once, DINO-WM and GOMAA-Geo not at
  all. \emph{Row 2} ($C6$, forest, right-edge goal): the reactive policies
  reach the goal by following the border, AeroEVA takes interior
  routes, and DINO-WM remains near the bottom of the scene. \emph{Row 3} ($C8$,
  corner to corner): the cultivated goal field has to be found across
  farmland and warehouses; one AeroEVA roll-out succeeds, every
  baseline fails.}
  \label{fig:qual-xbddis}
\end{figure}
\begin{figure}[t]
  \centering
  \includegraphics[width=\linewidth]{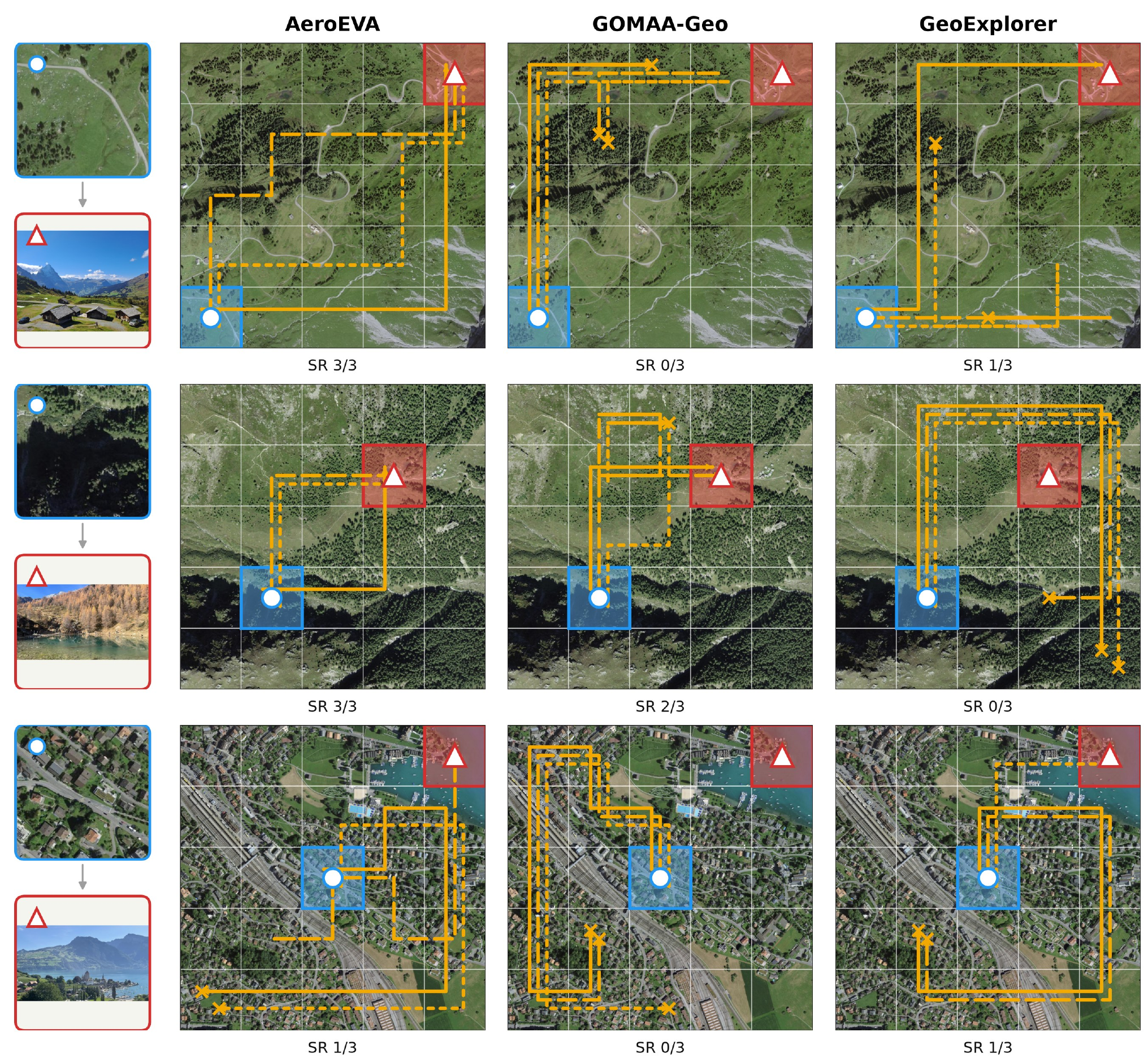}
  \setlength{\abovecaptionskip}{2pt}
\caption{\textbf{SwissViewMonuments, ground-photo goal.} The goal is a
  street-level photograph of the monument (red frame); the agent must
  find the aerial cell it was taken from. \emph{Row 1} ($C8$, alpine
  pass): AeroEVA reaches the cell in all three roll-outs while the
  reactive policies sweep the far side of the scene. \emph{Row 2} ($C4$,
  mountain lake): GOMAA-Geo also succeeds twice, GeoExplorer follows the
  border and misses. \emph{Row 3} ($C4$, lakeside town): a hard case in
  which a lake-shore photograph has to be matched to a dense urban view;
  every method succeeds at most once.}
  \label{fig:qual-svm}
\end{figure}

\begin{figure}[t]
  \centering
  \includegraphics[width=\linewidth]{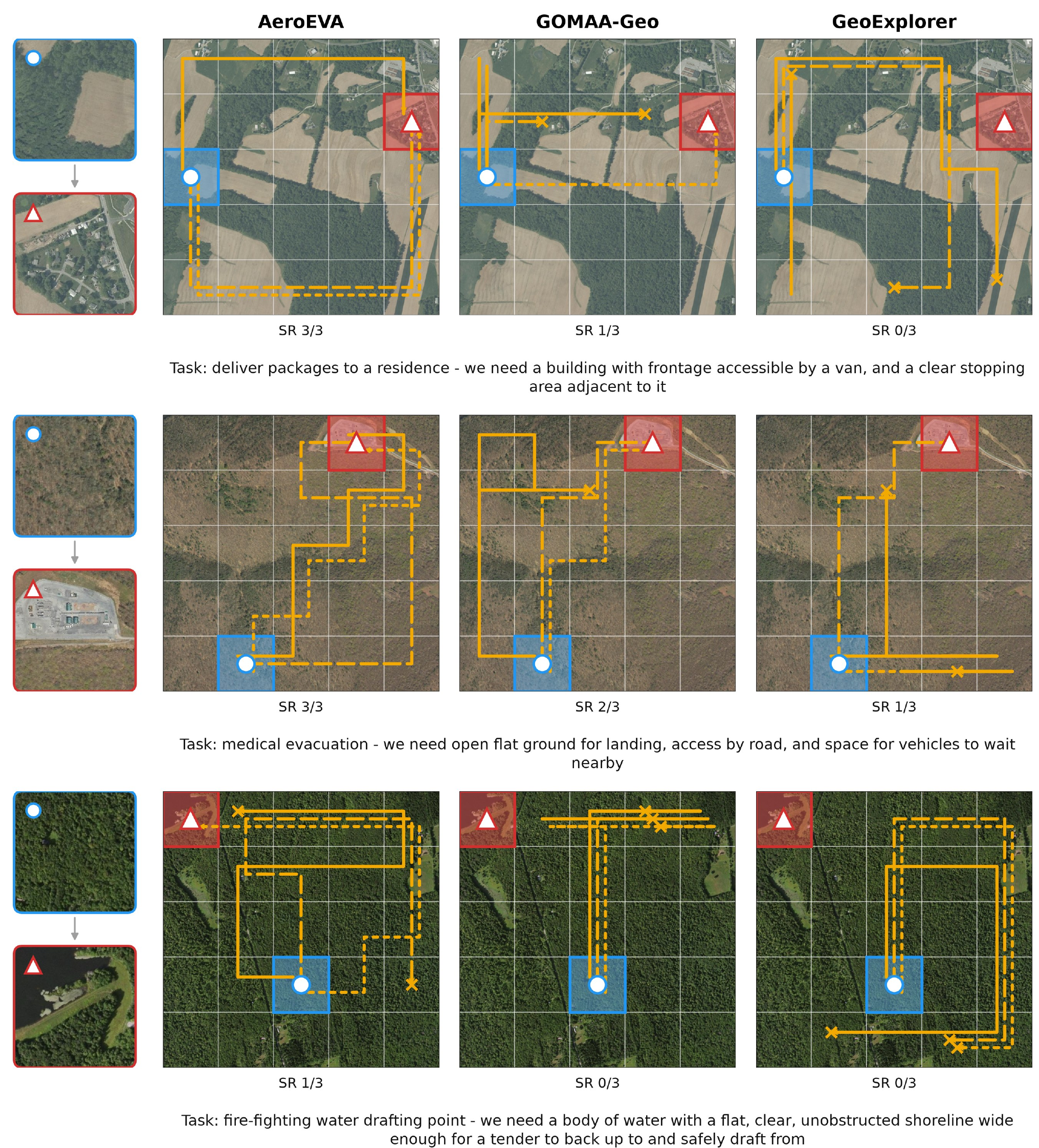}
  \setlength{\abovecaptionskip}{2pt}
\caption{\textbf{AeroTask, language-specified goal.} The goal is the
  task description printed under each row; no goal image is given and the
  foresight tool is off for every method. The red frame shows the aerial
  view of the target cell for the reader only. \emph{Row 1} ($C5$,
  package delivery): AeroEVA reaches the residence with van access
  in all three roll-outs, GOMAA-Geo once, GeoExplorer never. \emph{Row 2}
  ($C6$, helicopter medical evacuation): the open landing ground is found
  by AeroEVA in every roll-out and by GOMAA-Geo in two; GeoExplorer
  reaches it once. \emph{Row 3} ($C5$, fire-fighting water drafting
  point): the required shoreline has to be inferred from the description
  alone; AeroEVA succeeds once and both reactive policies fail.}
  \label{fig:qual-aerotask}
\end{figure}

Table~\ref{tab:app-scenarios} reports success by application scenario on the 4{,}136-instance AeroTask set, pooled over $C3$--$C6$, with language goals and the tool off.

\begin{table}[t]
\setlength{\abovecaptionskip}{2pt}
\caption{\small\textbf{Evaluating task-grounded search across application scenarios.}
AeroTask success (\%) pooled over $C3$--$C6$.}
\label{tab:app-scenarios}
\centering\smallskip
\footnotesize
\setlength{\tabcolsep}{4pt}
\begin{tabular}{@{}l r ccc@{}}
\toprule
Application scenario & $n$ & GOMAA-Geo & GeoExplorer & AeroEVA \\
\midrule
Emergency response & 887 & 37.8 & 37.4 & \textbf{51.2} \\
Agriculture and livestock & 668 & 41.8 & 41.3 & \textbf{47.6} \\
Logistics and delivery & 499 & 36.9 & 36.1 & \textbf{44.5} \\
Recreation and events & 443 & 28.4 & 33.9 & \textbf{47.2} \\
Environmental monitoring & 373 & 45.6 & 44.0 & \textbf{48.5} \\
Infrastructure inspection and repair & 332 & 38.9 & 38.6 & \textbf{45.8} \\
Construction and extraction & 219 & 34.2 & 38.8 & \textbf{46.1} \\
Urban planning and traffic & 208 & 44.2 & 38.5 & \textbf{49.0} \\
Aviation and drone operations & 160 & 35.6 & 38.8 & \textbf{45.0} \\
Maritime and waterfront & 127 & 26.8 & 29.1 & \textbf{45.7} \\
Field basing and survey & 118 & 44.1 & \textbf{50.8} & \textbf{50.8} \\
Forestry & 88 & 42.0 & 31.8 & \textbf{58.0} \\
Damage assessment & 14 & -- & -- & -- \\
\bottomrule
\end{tabular}

\end{table}

\section{Inverse-Dynamics Probe}
\label{sec:app-probe}

\subsection{Probe Protocol}
\label{app:probe-protocol}

We use inverse dynamics to probe representations of environment dynamics,
recovering the navigation action from current and subsequent observations.
Figure~\ref{fig:invdyn} uses the same inverse-dynamics readout
architecture for all features: subtraction of the training-split mean token,
per-token L2 normalization, a shared 64-dimensional linear projection without
spatial pooling, and an MLP on
$[z_t,z_{t+1},z_{t+1}-z_t]$ for each ordered adjacent pair,
where $z_t$ and $z_{t+1}$ are the flattened projected token features
of the current and next observations, respectively.
We fit the readout on the 831 MASA training scenes, reserving every tenth
scene for early stopping, and evaluate on the 178 held-out scenes.

The curves compare the released Qwen3-VL-4B with two supervised
configurations: Action SFT, trained with the action-prediction loss only, and
Joint action--transition SFT (full), which adds $\mathcal{L}_{\mathrm{vis}}$,
goal-relative and next-view textual supervision and the prediction tool, and
initializes GRPO. Both SFT checkpoints are trained for the same
$1{,}125$ updates on the same data with the same schedule and the same
trainable VLM parameters; Joint SFT additionally trains the 6.0M-parameter
visual prediction head (Appendix~\ref{app:visual-predictor}). The
configurations differ in supervision and tool use.
For context, frozen Sat2Cap and DINOv3 achieve $35.7\%$ and $88.9\%$,
respectively, under the same probe. Scene-level bootstrap 95\% intervals are
within $\pm1.7$ percentage points for every estimate.
\par
\endgroup

%% file: figures/aerotask_distribution.tex
\begin{figure}[t]
  \centering
  \includegraphics[width=\linewidth]{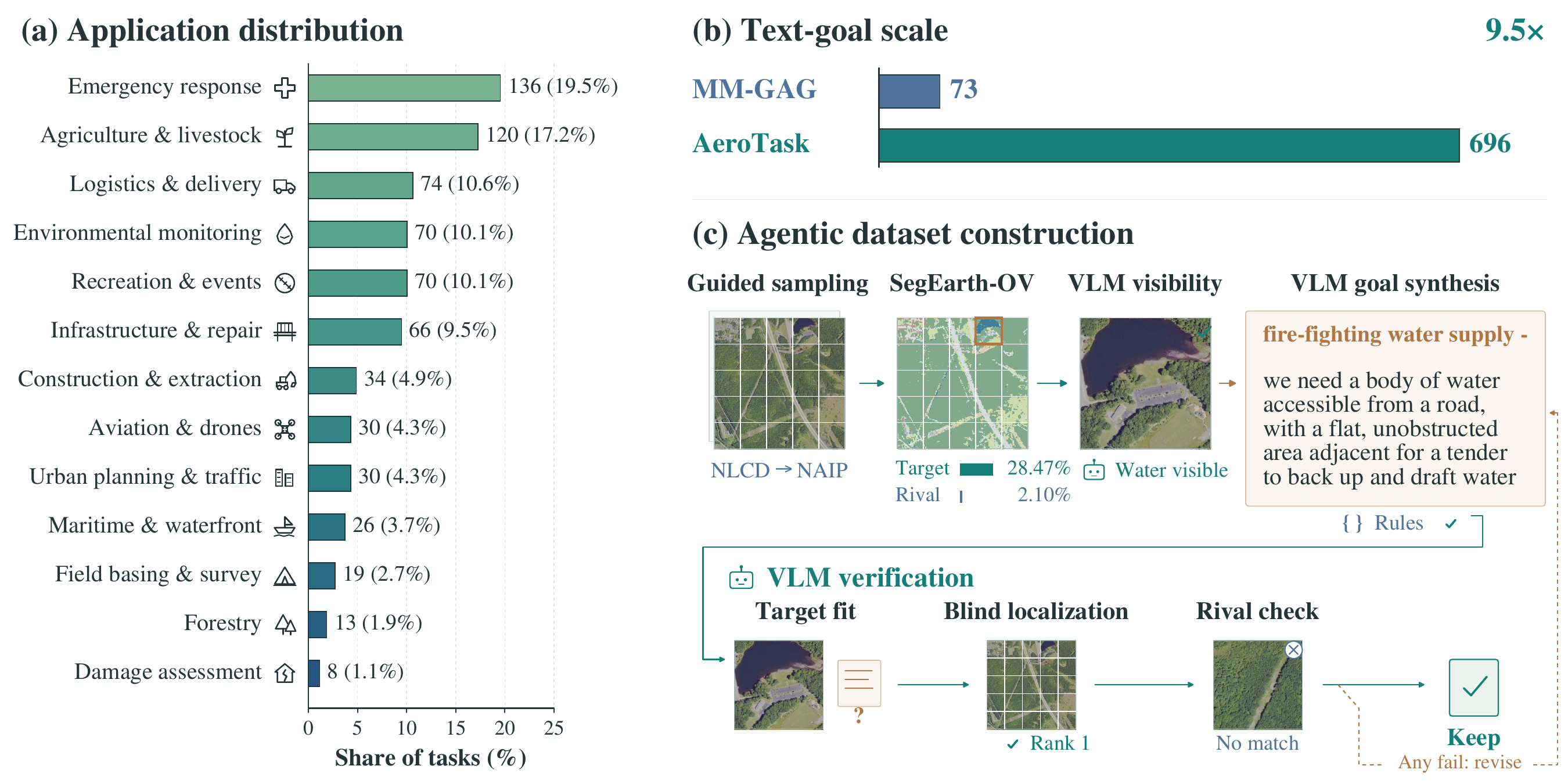}
  \caption{\textbf{AeroTask spans 13 applications with 696 task-grounded goals.}
  (a,b) The full release contains $9.5\times$ as many text-goal records as
  reported for MM-GAG (73)~\citep{sarkar2024gomaa}.
  (c) Geospatial sampling, segmentation, and VLM verification connect
  operational requirements to visible target features, illustrated by
  firefighting water supply.}
  \label{fig:aerotask-distribution}
\end{figure}

%% file: figures/aerotask_task_examples.tex
\begin{figure}[!tp]
  \centering
  \begingroup
  \definecolor{aerostart}{RGB}{34,126,202}
  \definecolor{aerogoal}{RGB}{213,61,72}
  \newcommand{\aerotaskmarker}[4]{%
    \put(#1,#2){%
      \color{#3}\linethickness{1pt}%
      \put(0,0){\line(1,0){20}}%
      \put(0,20){\line(1,0){20}}%
      \put(0,0){\line(0,1){20}}%
      \put(20,0){\line(0,1){20}}%
      \makebox(20,20){\color{white}\bfseries #4}%
    }%
  }
  \newcommand{\aerotaskexample}[8]{%
    \begin{minipage}[t]{0.318\linewidth}
      \vspace{0pt}\raggedright
      \small
      \parbox[t][23pt][t]{\linewidth}{\textbf{(#1) #2}}\par
      \setlength{\unitlength}{0.0059\linewidth}%
      \begin{picture}(100,100)%
        \put(0,0){\includegraphics[width=100\unitlength]{figures/aerotask-task-examples/#3-scene.jpg}}%
        {\color{white}\linethickness{0.2pt}%
          \multiput(20,0)(20,0){4}{\line(0,1){100}}%
          \multiput(0,20)(0,20){4}{\line(1,0){100}}}%
        \aerotaskmarker{#5}{#6}{aerostart}{S}%
        \aerotaskmarker{#7}{#8}{aerogoal}{G}%
      \end{picture}\hfill
      \includegraphics[width=0.36\linewidth]{figures/aerotask-task-examples/#3-target.png}\par
      \vspace{4pt}
      #4\par
    \end{minipage}%
  }
  \input{figures/aerotask-task-examples/panels}
  \endgroup
  \caption{\textbf{AeroTask task examples.}
  Nine tasks illustrate application-oriented language goals. Each panel pairs
  the complete \emph{task-hard} instruction with its search scene (left) and
  target-cell crop (right). Blue S and red G mark the recorded start and goal
  in the $5\times5$ grid. Full scenes, location markers, and target crops are
  shown for the reader; the agent receives local observations and the language
  goal. The damage-assessment instruction specifies a task, not a confirmed
  damage label.}
  \label{fig:aerotask-task-examples}
\end{figure}

%% file: figures/aerotask-task-examples/panels.tex
\aerotaskexample{a}{Emergency response}{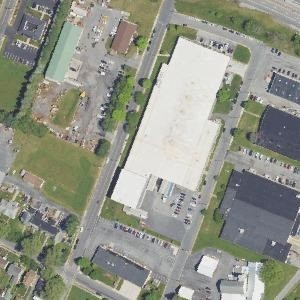}{paved area large enough for a fleet to assemble with direct road access for vehicles to enter and exit safely and adjacent to a large building with parking spaces}{20}{60}{80}{0}
\hfill
\aerotaskexample{b}{Logistics and delivery}{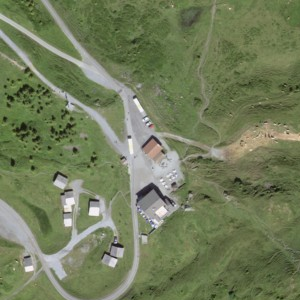}{deliver packages to a building - we need a paved area for vehicle access and a building frontage for drop-off}{80}{20}{0}{80}
\hfill
\aerotaskexample{c}{Field basing and survey}{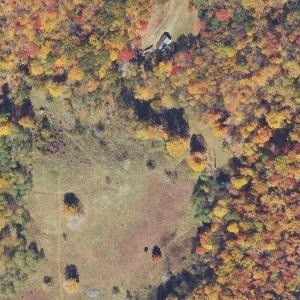}{temporary camp - we need dry level grass, vehicle access}{60}{40}{80}{0}
\par\vspace{12pt}
\aerotaskexample{d}{Construction and extraction}{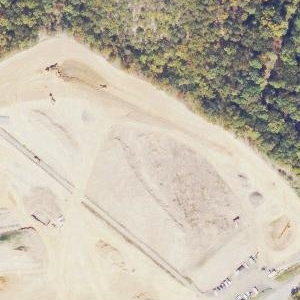}{land reclamation planning - disturbed ground to be brought back - we need exposed bare earth with visible grading and access tracks, a paved surface with parking and buildings nearby}{60}{0}{80}{60}
\hfill
\aerotaskexample{e}{Recreation and events}{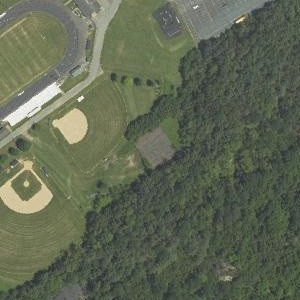}{crowd-management planning - we need a paved surface, a baseball field adjacent to it}{20}{0}{0}{40}
\hfill
\aerotaskexample{f}{Agriculture and livestock}{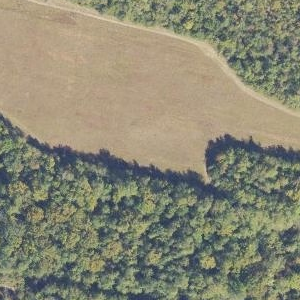}{crop treatment - we need open cultivated land, access path along the edge}{0}{0}{60}{60}
\par\vspace{12pt}
\aerotaskexample{g}{Environmental monitoring}{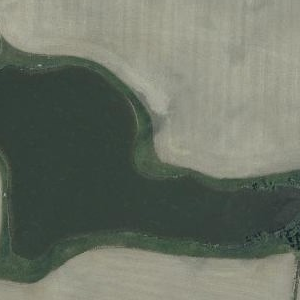}{collect water samples - we need open water accessible by land, away from any discharge point}{40}{20}{60}{60}
\hfill
\aerotaskexample{h}{Damage assessment}{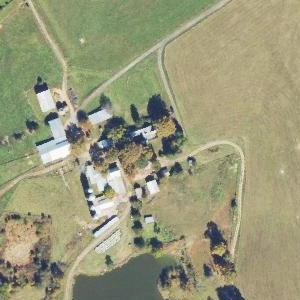}{assess structural damage to buildings - we need accessible buildings, street-level approach, no obstructions, and presence of multiple buildings in close proximity}{20}{40}{40}{80}
\hfill
\aerotaskexample{i}{Urban planning and traffic}{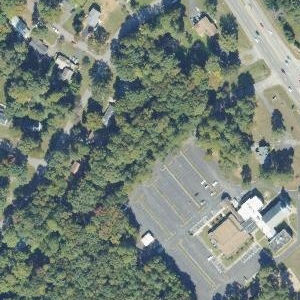}{count parking bay usage - we need paved lot with marked spaces, accessible from road, surrounded by buildings or trees}{40}{80}{0}{60}

%% file: sections/appendix_method.tex
\section{Implementation and Training Details}
\label{app:method}

\subsection{Visual Predictor and Feature Alignment}
\label{app:visual-predictor}

We use Qwen3-VL-4B-Instruct as the policy backbone.
At the $224\times224$ resolution used for prediction, its
post-merger visual grid has $8\times8$ tokens of dimension
2560. The predictor reads a band of width three from the
side selected by the action: $n=8$, $d_v=2560$, and $w=3$ in
Eq.~\ref{eq:visual-prediction}. We orient this band as an
$8\times3\times2560$ tensor with the position nearest the
next cell at band index zero. Tokens are ordered left-to-right
for horizontal bands and top-to-bottom for vertical bands.
The predictor outputs a single row of neighboring patch tokens
(or a column, depending on the action). Tool scoring compares these tokens
with goal patch tokens at the same positions.

For each of the eight positions along the input band, the three tokens
across the band are concatenated into a 7680-dimensional
vector. A linear projection maps it to 512 dimensions, and
a learned action embedding is added. Two one-dimensional
convolutional layers, each with 512 channels, kernel size
three, padding one, and GELU activation, mix information
along the selected row or column. Linear interpolation expands its length
from eight to fourteen; a final linear layer maps each
position to 1024 dimensions, giving $K=14$ and $d_z=1024$
in Eq.~\ref{eq:visual-prediction}. The head has 6.0M parameters.

The frozen DINOv3 encoder produces fourteen-by-fourteen
patch tokens from the next $224\times224$ image. We use the
final-layer patch features, excluding class and register
tokens. We select fourteen neighboring patch tokens as the target
$Z_{t+1}$ defined in Section~\ref{sec:method-prediction}. For unit-normalized
tokens, the squared error summed over feature channels
equals twice one minus their cosine similarity.
Eq.~\ref{eq:visual-loss} averages this error over aligned
token positions and transitions. Target features are
detached. The visual loss reaches the Qwen vision tower,
its native merger, and the prediction head, but bypasses
the language decoder.

\subsection{Trajectory Construction and Textual Targets}
\label{app:text-targets}

\paragraph{Recorded actions and supervision.}
Training trajectories sample legal cardinal moves uniformly
until reaching the goal or exhausting the move budget.
For each visited state, the optimal action label is sampled
uniformly among legal moves that reduce Manhattan distance
to the goal. These trajectories are generated offline:
the action labels do not change the recorded behavior
trajectory. The serialized assistant strings and subsequent
observations retain that behavior. Only the action-word
cross-entropy labels are replaced by the optimal action
tokens; the input token sequence is unchanged. The
implementation checks that the substituted spans have
equal token length. Consequently, textual next-view
targets and visual prediction targets both remain
conditioned on the recorded action $a_t$.

Each conversation starts with the task instructions, goal
image, and current observation, followed by alternating
assistant responses and environment observations.
Position, elapsed steps, legal moves, and tool evidence
accompany each view. The last successor image is used
as a visual target even when it does not appear as a
further conversation turn.

\paragraph{Text schema.}
The complete response has the ordered fields
\begin{quote}
\small\ttfamily
<belief>JUDGMENT</belief><answer>ACTION</answer>\\
<transitions>DESCRIPTION</transitions>
\end{quote}
The first field encodes whether the goal is adjacent to
the current position: \texttt{nearby} if the pre-action
Manhattan distance is exactly one, and \texttt{faraway}
otherwise. It is part of the structured textual modeling
objective, not a separate model or training stage.
The description predicts the cell reached by the recorded
action in SFT and by the generated action at inference.
Because it follows the action, it cannot condition that
same action token. Earlier teacher-forced descriptions
are available in the SFT history; inference uses the
model's own generated responses.

We use SegEarth-OV3 to generate offline semantic maps and
convert each recorded transition into a structured next-view
description using the deterministic rules below.
The maps use twelve classes: building, road, parking, vehicle,
tree, grass, cropland, bare soil, water, pool, sports field,
and sand. Class proportions exclude unlabeled pixels.
The four fields always occur in the order
\texttt{cover}, \texttt{entry}, \texttt{change}, and
\texttt{salient}:
\begin{itemize}
\item \texttt{cover}: up to two largest next-cell class
proportions of at least 2\%. Their bins
are \texttt{low} below 25\%, \texttt{medium} from 25\% to
below 50\%, \texttt{high} from 50\% to below 75\%, and
\texttt{dominant} at least 75\%.
\item \texttt{entry}: up to two most prevalent classes
with at least 15\% coverage in the next cell's
10\%-width strip nearest the current cell.
\item \texttt{change}: up to two classes with the largest
absolute coverage changes of at least ten percentage
points. A class appears or disappears when its coverage
crosses the 2\% presence threshold; otherwise the label
is \texttt{increase} or \texttt{decrease}.
\item \texttt{salient}: vehicle, pool, and sports field,
in that fixed order, when next-cell coverage is at least
0.3\%.
\end{itemize}
Class names and attributes use underscores, fields are
separated by semicolons, and items by commas. Empty
entry, change, or salient lists are written as
\texttt{none}. If either transition endpoint has less
than 70\% labeled pixels, we omit its transition-description
tag while retaining the action and goal-relative text.

An observed training label for a rightward move is
\begin{quote}
\small\ttfamily
cover=building\_medium,grass\_medium;\\
entry=building,grass;\\
change=bare\_soil\_decrease;salient=vehicle
\end{quote}
This label describes the move from cell $(0,0)$ to $(0,1)$
in training scene \texttt{img\_394}. Semantic maps and hidden goal coordinates
supply training labels; neither is inserted into an
observation prompt.

\paragraph{SFT corpus.}
The SFT corpus contains 24{,}000 trajectories from 800 MASA training
scenes, with transition descriptions retained for 96.2\% of its
230{,}369 steps. The remaining 31 training scenes supply 300 internal
validation trajectories (2{,}850 steps), separate from the 178-scene
benchmark validation split. These are automatic semantic pseudo-labels;
coverage does not establish annotation accuracy.

\paragraph{Tool evidence and availability.}
The observation contains a \texttt{<pred>} field mapping
\texttt{up}, \texttt{down}, \texttt{left}, and
\texttt{right} to scores or \texttt{null}.
The system prompt explains the one-step prediction
interface, asks the agent to assess goal adjacency,
and cautions that a favored direction is unreliable
for a distant goal. In SFT, the availability draw is
deterministic for each trajectory record, so all its
turns retain the same mask across epochs and workers.
In RL, the draw is deterministic for the episode seed;
the eight rollouts of a group share it. Each procedure
drops evidence with probability $0.5$ over its records
or seeds. Dropping evidence preserves the field and
sets all four values to \texttt{null}.

\subsection{Optimization and Parameter Updates}
\label{app:sft-recipe}

Table~\ref{tab:training-recipe} separates initialization
from the full joint SFT and subsequent RL. Both SFT
phases update the full VLM and the visual prediction
head. The tool uses an independent frozen copy from
initialization, including while the trainable head
continues to change. We export the joint-SFT VLM
for RL; the training-only visual head is not an
auxiliary RL actor branch.

\begin{table}[ht]
\centering
\small
\caption{\textbf{Joint SFT trains foresight and actions; RL refines the VLM policy.}}
\label{tab:training-recipe}
\begin{tabular}{p{0.19\linewidth}p{0.32\linewidth}p{0.22\linewidth}p{0.15\linewidth}}
\toprule
Phase & Objective & Updated modules & Duration \\
\midrule
\raggedright Predictor initialization &
Action-token loss $+\,0.5\mathcal{L}_{\mathrm{vis}}$ &
Full VLM and predictor & 2 epochs \\
\addlinespace
\raggedright Joint multimodal SFT &
Action/text-token loss $+\,0.5\mathcal{L}_{\mathrm{vis}}$ &
Full VLM and predictor & 1 epoch \\
\addlinespace
\raggedright Multi-turn RL &
Navigation GRPO and entropy &
Full VLM & 300 updates \\
\bottomrule
\end{tabular}
\end{table}

Both SFT phases use AdamW with $(\beta_1,\beta_2)=(0.9,0.999)$,
weight decay $0.01$, cosine learning-rate decay, and
3\% warmup. The VLM, including the vision tower and
native visual merger, uses learning rate $10^{-5}$;
the prediction head uses $10^{-4}$. Four GPUs, two
trajectories per device, and eight gradient-accumulation
steps give a global batch of 64 trajectories. Token
losses supervise the response format and targets active
in each phase: initialization uses action-format
supervision, while joint SFT adds the textual targets
and mixed tool evidence.

\subsection{Multi-Turn RL Recipe}
\label{app:rl-recipe}

\paragraph{Return and reward gates.}
Let $d_t$ be the pre-action Manhattan distance to the
goal, $b_t=\mathbf{1}\{d_t=1\}$ its adjacency target,
and $\widehat b_t$ the parsed textual judgment.
Let the binary indicators $m_t^{\mathrm{parse}}$,
$m_t^{\mathrm{fmt}}$, and $m_t^{\mathrm{goal}}$ denote,
respectively, a parsable judgment, a valid complete
response format with an accepted cardinal action,
and an executed move that reaches the goal. The active
per-turn reward is
\vspace{-3pt}
\begin{equation}
\label{eq:reward-detail}
r_t=m_t^{\mathrm{goal}}+0.05m_t^{\mathrm{fmt}}+
m_t^{\mathrm{parse}}\,w_{b_t}\big(2\mathbf{1}\{\widehat b_t=b_t\}-1\big).
\vspace{-3pt}
\end{equation}
Here $w_{b_t}$ is the proximity-reward weight for adjacency
target $b_t$, with $w_1=0.10$ and $w_0=0.02$.
The proximity term is zero for a missing or invalid
judgment and is otherwise independent of the full-format
gate. The parser can extract a cardinal action even
when the complete response is malformed, so success
does not require $m_t^{\mathrm{fmt}}=1$. Full-format validity
includes the grammar of the transition-description field, but
no reward scores that description's semantic content.
An off-grid cardinal action can be syntactically valid;
it leaves the position unchanged and consumes a move.
There is no distance-progress shaping, step penalty,
revisit penalty, or separate invalid-action penalty.
Entering the target on the final allowed move still
counts as success. Returns are sums over at most ten
interaction turns.

\paragraph{Trajectory advantages and policy surrogate.}
For each initial episode, we sample $G=8$ trajectories with the
same goal, start state, and tool-availability mask. Let
$R_i=\sum_t r_{i,t}$ be trajectory $i$'s undiscounted return.
Its group-relative advantage is
\vspace{-3pt}
\begin{equation}
\label{eq:grpo-advantage}
A_i=\frac{R_i-\bar R}{\sigma_R+10^{-6}},\qquad
\bar R=\frac{1}{G}\sum_{i=1}^G R_i,
\vspace{-3pt}
\end{equation}
where $\sigma_R$ is the sample standard deviation within the
group. The same episode advantage supervises all generated
assistant tokens, with environment and user tokens masked out.
Writing $\rho_{i,k}$ for the policy likelihood ratio used by
the actor update at generated token $k$, the clipped surrogate is
\vspace{-3pt}
\begin{equation}
\label{eq:grpo-objective}
\ell_{i,k}=\min\!\left(
\rho_{i,k}A_i,
\operatorname{clip}(\rho_{i,k},1-\epsilon,1+\epsilon)A_i
\right),\qquad \epsilon=0.2.
\vspace{-3pt}
\end{equation}
The update averages generated-token objectives within each
trajectory and includes entropy regularization, as specified below.

\paragraph{Group filtering and objective.}
Each update samples 32 initial episodes and eight
trajectories per episode, for 256 trajectories before
filtering. We compute Eq.~\ref{eq:grpo-advantage},
then sort episode groups by their return variance
and retain groups accounting for at least 90\% of
the total variance. If every group has zero variance,
all are retained. With $N$ original groups and
$N_{\mathrm{keep}}$ retained groups, the implementation
rescales their advantages as
$A_i'=\sqrt{N_{\mathrm{keep}}/N}\,A_i$.
Let $\ell_{i,k}'$ be the clipped surrogate in
Eq.~\ref{eq:grpo-objective} with $A_i'$ substituted.
The minimized policy loss is
\vspace{-3pt}
\begin{equation}
\label{eq:rl-exact}
\begin{aligned}
\mathcal{L}_{\mathrm{RL}}&=
-\frac{1}{256}\sum_{i\in\mathrm{kept}}
\frac{1}{|\mathcal{M}_i|}\sum_{k\in\mathcal{M}_i}
\big[u_{i,k}+0.005\mathcal{H}_{i,k}\big],\\
u_{i,k}&=
\begin{cases}
\max(\ell_{i,k}',3A_i'), & A_i'<0,\\
\ell_{i,k}', & A_i'\geq0.
\end{cases}
\end{aligned}
\vspace{-3pt}
\end{equation}
Here $\mathcal{M}_i$ contains trajectory $i$'s generated
assistant tokens and $\mathcal{H}_{i,k}$ is the policy
entropy at that token. With one trajectory per
microbatch, token averaging occurs within each
trajectory; accumulation retains the nominal
batch denominator of 256 after filtering.
Neither a KL reward penalty nor an actor KL loss is
enabled. The configured clipping interval is
$[0.8,1.2]$ with dual-clip coefficient three.
The recipe uses one PPO epoch and a nominal single
global minibatch of 256 trajectories before filtering.
In this single-minibatch path, the implementation uses
detached current log probabilities as the denominator,
so the likelihood ratio is one at the update and
clipping is inactive.

The RL learning rate is $10^{-6}$, gradient clipping
is one, and the per-device microbatch is one trajectory
on four GPUs. Training uses temperature one and
top-$p$ one; validation uses greedy decoding.
The rollout allows at most 96 generated tokens per
assistant turn. The main training environment uses a
$5\times5$ grid, $224\times224$ observations, initial
Manhattan distances from three to six, and a ten-move
budget.

%% file: main.bbl
\begin{thebibliography}{39}
\providecommand{\natexlab}[1]{#1}
\providecommand{\url}[1]{\texttt{#1}}
\expandafter\ifx\csname urlstyle\endcsname\relax
  \providecommand{\doi}[1]{doi: #1}\else
  \providecommand{\doi}{doi: \begingroup \urlstyle{rm}\Url}\fi

\bibitem[Assran et~al.(2023)Assran, Duval, Misra, Bojanowski, Vincent, Rabbat, LeCun, and Ballas]{assran2023self}
Mahmoud Assran, Quentin Duval, Ishan Misra, Piotr Bojanowski, Pascal Vincent, Michael Rabbat, Yann LeCun, and Nicolas Ballas.
\newblock Self-supervised learning from images with a joint-embedding predictive architecture.
\newblock In \emph{2023 IEEE/CVF Conference on Computer Vision and Pattern Recognition (CVPR)}, pp.\  15619--15629. IEEE, 2023.

\bibitem[Assran et~al.(2025)Assran, Bardes, Fan, Garrido, Howes, Muckley, Rizvi, Roberts, Sinha, Zholus, et~al.]{assran2025v}
Mido Assran, Adrien Bardes, David Fan, Quentin Garrido, Russell Howes, Matthew Muckley, Ammar Rizvi, Claire Roberts, Koustuv Sinha, Artem Zholus, et~al.
\newblock V-jepa 2: Self-supervised video models enable understanding, prediction and planning.
\newblock \emph{arXiv preprint arXiv:2506.09985}, 2025.

\bibitem[Bai et~al.(2025)Bai, Cai, Chen, Chen, Chen, Cheng, Deng, Ding, Gao, Ge, et~al.]{bai2025qwen3}
Shuai Bai, Yuxuan Cai, Ruizhe Chen, Keqin Chen, Xionghui Chen, Zesen Cheng, Lianghao Deng, Wei Ding, Chang Gao, Chunjiang Ge, et~al.
\newblock Qwen3-vl technical report.
\newblock \emph{arXiv preprint arXiv:2511.21631}, 2025.

\bibitem[Bar et~al.(2025)Bar, Zhou, Tran, Darrell, and LeCun]{bar2025navigation}
Amir Bar, Gaoyue Zhou, Danny Tran, Trevor Darrell, and Yann LeCun.
\newblock Navigation world models.
\newblock In \emph{2025 IEEE/CVF Conference on Computer Vision and Pattern Recognition (CVPR)}, pp.\  15791--15801. IEEE, 2025.

\bibitem[Bardes et~al.(2024)Bardes, Garrido, Ponce, Chen, Rabbat, LeCun, Assran, and Ballas]{bardes2024revisiting}
Adrien Bardes, Quentin Garrido, Jean Ponce, Xinlei Chen, Michael Rabbat, Yann LeCun, Mahmoud Assran, and Nicolas Ballas.
\newblock Revisiting feature prediction for learning visual representations from video.
\newblock \emph{arXiv preprint arXiv:2404.08471}, 2024.

\bibitem[Chen et~al.(2021)Chen, Lu, Rajeswaran, Lee, Grover, Laskin, Abbeel, Srinivas, and Mordatch]{chen2021decision}
Lili Chen, Kevin Lu, Aravind Rajeswaran, Kimin Lee, Aditya Grover, Misha Laskin, Pieter Abbeel, Aravind Srinivas, and Igor Mordatch.
\newblock Decision transformer: Reinforcement learning via sequence modeling.
\newblock \emph{Advances in neural information processing systems}, 34:\penalty0 15084--15097, 2021.

\bibitem[Chen et~al.(2025)Chen, Zhu, Wang, Zhang, Wang, Gao, Xiao, Teh, He, and Li]{chen2025internalizing}
Shiqi Chen, Tongyao Zhu, Zian Wang, Jinghan Zhang, Kangrui Wang, Siyang Gao, Teng Xiao, Yee~Whye Teh, Junxian He, and Manling Li.
\newblock Internalizing world models via self-play finetuning for agentic rl.
\newblock \emph{arXiv preprint arXiv:2510.15047}, 2025.

\bibitem[Dewitz(2023)]{usgs2023nlcd2021}
Jon Dewitz.
\newblock {National Land Cover Database (NLCD)} 2021 products.
\newblock U.S. Geological Survey data release, 2023.
\newblock URL \url{https://doi.org/10.5066/P9JZ7AO3}.

\bibitem[Gao et~al.(2026)Gao, Li, You, Liu, Zhen, Chen, Chen, Tang, Wang, Tang, et~al.]{gao2026openfly}
Yunpeng Gao, Chenhui Li, Zhongrui You, Junli Liu, Li~Zhen, Pengan Chen, Qizhi Chen, Zhonghan Tang, Liansheng Wang, Yiwen Tang, et~al.
\newblock Openfly: A comprehensive platform for aerial vision-language navigation.
\newblock In \emph{International Conference on Learning Representations}, volume 2026, pp.\  101858--101871, 2026.

\bibitem[Gu et~al.(2026)Gu, Zhou, Luo, and Wang]{gu2026geoworld}
Renjie Gu, Kaichen Zhou, Yan Luo, and Mengyu Wang.
\newblock Geoworld-vlm: Geometry from world models for vision-language models.
\newblock \emph{arXiv preprint arXiv:2605.16713}, 2026.

\bibitem[Gupta et~al.(2019)Gupta, Hosfelt, Sajeev, Patel, Goodman, Doshi, Heim, Choset, and Gaston]{gupta2019xbd}
Ritwik Gupta, Richard Hosfelt, Sandra Sajeev, Nirav Patel, Bryce Goodman, Jigar Doshi, Eric Heim, Howie Choset, and Matthew Gaston.
\newblock xbd: A dataset for assessing building damage from satellite imagery.
\newblock \emph{arXiv preprint arXiv:1911.09296}, 2019.

\bibitem[Ji et~al.(2026)Ji, Zhu, Zhao, Liu, Gao, Zhao, Qiu, Hu, and Yin]{ji2026towards}
Yatai Ji, Zhengqiu Zhu, Yong Zhao, Beidan Liu, Chen Gao, Yihao Zhao, Sihang Qiu, Yue Hu, and Quanjun Yin.
\newblock Towards autonomous uav visual object search in city space: Benchmark and agentic methodology.
\newblock In \emph{Proceedings of the AAAI Conference on Artificial Intelligence}, volume~40, pp.\  18342--18350, 2026.

\bibitem[Lee et~al.(2025)Lee, Miyanishi, Kurita, Sakamoto, Azuma, Matsuo, and Inoue]{lee2025citynav}
Jungdae Lee, Taiki Miyanishi, Shuhei Kurita, Koya Sakamoto, Daichi Azuma, Yutaka Matsuo, and Nakamasa Inoue.
\newblock Citynav: A large-scale dataset for real-world aerial navigation.
\newblock In \emph{2025 IEEE/CVF International Conference on Computer Vision (ICCV)}, pp.\  5912--5922. IEEE, 2025.

\bibitem[Li et~al.(2026{\natexlab{a}})Li, Peng, Zhao, Hu, Liu, Su, and Li]{li2026tapo}
Cong Li, Peixi Peng, Yisen Zhao, Xinyu Hu, Shudong Liu, Zhan Su, and Zhuojian Li.
\newblock Tapo: Transition-aware policy optimization for llm agents.
\newblock \emph{arXiv preprint arXiv:2607.27973}, 2026{\natexlab{a}}.

\bibitem[Li et~al.(2026{\natexlab{b}})Li, Hou, Ma, Lai, Han, Bai, Guo, Zhang, and Guo]{li2026you}
Haoxi Li, Qinglin Hou, Jianfei Ma, Jinxiang Lai, Tao Han, Sikai Bai, Jingcai Guo, Jie Zhang, and Song Guo.
\newblock What you think is what you see: Driving exploration in vlm agents via visual-linguistic curiosity.
\newblock \emph{arXiv preprint arXiv:2605.03782}, 2026{\natexlab{b}}.

\bibitem[Li et~al.(2025{\natexlab{a}})Li, Liu, Cao, Bai, Zhou, Meng, and Wang]{li2025segearth}
Kaiyu Li, Ruixun Liu, Xiangyong Cao, Xueru Bai, Feng Zhou, Deyu Meng, and Zhi Wang.
\newblock Segearth-ov: Towards training-free open-vocabulary segmentation for remote sensing images.
\newblock In \emph{2025 IEEE/CVF Conference on Computer Vision and Pattern Recognition (CVPR)}, pp.\  10545--10556. IEEE, 2025{\natexlab{a}}.

\bibitem[Li et~al.(2025{\natexlab{b}})Li, Zhang, Wang, Deng, Wang, Meng, and Cao]{li2025segearth3}
Kaiyu Li, Shengqi Zhang, Yujie Wang, Yupeng Deng, Zhi Wang, Deyu Meng, and Xiangyong Cao.
\newblock Segearth-ov3: Exploring sam 3 for open-vocabulary semantic segmentation in remote sensing images.
\newblock \emph{arXiv preprint arXiv:2512.08730}, 2025{\natexlab{b}}.

\bibitem[Liu et~al.(2023)Liu, Zhang, Qi, Wang, Zhang, and Wu]{liu2023aerialvln}
Shubo Liu, Hongsheng Zhang, Yuankai Qi, Peng Wang, Yanning Zhang, and Qi~Wu.
\newblock Aerialvln: Vision-and-language navigation for uavs.
\newblock In \emph{2023 IEEE/CVF International Conference on Computer Vision (ICCV)}, pp.\  15338--15348. IEEE, 2023.

\bibitem[Liu et~al.(2026)Liu, Wang, Wang, and Li]{liu2026comap}
Youwei Liu, Jian Wang, Hanlin Wang, and Wenjie Li.
\newblock Comap: Co-evolving world models and agent policies for llm agents.
\newblock \emph{arXiv preprint arXiv:2606.02372}, 2026.

\bibitem[Lu et~al.(2026)Lu, Lin, Liu, Wu, Lv, Wei, Zhu, Qian, Wang, Chen, et~al.]{lu2026policy}
Ning Lu, Baijiong Lin, Shengcai Liu, Jiahao Wu, Haoze Lv, Yanbin Wei, Lingting Zhu, Shengju Qian, Xin Wang, Ying-Cong Chen, et~al.
\newblock Policy and world modeling co-training for language agents.
\newblock \emph{arXiv preprint arXiv:2606.02388}, 2026.

\bibitem[Mi et~al.(2025)Mi, B{\'e}chaz, Chen, Bosselut, and Tuia]{mi2025geoexplorer}
Li~Mi, Manon B{\'e}chaz, Zeming Chen, Antoine Bosselut, and Devis Tuia.
\newblock Geoexplorer: Active geo-localization with curiosity-driven exploration.
\newblock In \emph{2025 IEEE/CVF International Conference on Computer Vision (ICCV)}, pp.\  6122--6131. IEEE, 2025.

\bibitem[{OpenAI}(2026)]{openai2026gpt54mini}
{OpenAI}.
\newblock Introducing {GPT-5.4 mini and nano}, March 2026.
\newblock URL \url{https://openai.com/index/introducing-gpt-5-4-mini-and-nano/}.

\bibitem[Pirinen et~al.(2022)Pirinen, Samuelsson, Backsund, and {\AA}str{\"o}m]{pirinen2022aerial}
Aleksis Pirinen, Anton Samuelsson, John Backsund, and Kalle {\AA}str{\"o}m.
\newblock Aerial view localization with reinforcement learning: Towards emulating search-and-rescue.
\newblock \emph{arXiv preprint arXiv:2209.03694}, 2022.

\bibitem[Qian et~al.(2026)Qian, Acikgoz, Li, Chen, Zhang, He, Luo, Tur, Hakkani-Tur, Li, et~al.]{qian2026current}
Cheng Qian, Emre~Can Acikgoz, Bingxuan Li, Xiusi Chen, Yuji Zhang, Bingxiang He, Qinyu Luo, Gokhan Tur, Dilek Hakkani-Tur, Yunzhu Li, et~al.
\newblock Current agents fail to leverage world model as tool for foresight.
\newblock In \emph{Proceedings of the 64th Annual Meeting of the Association for Computational Linguistics (Volume 1: Long Papers)}, pp.\  13686--13723, 2026.

\bibitem[Sarkar et~al.(2024)Sarkar, Sastry, Pirinen, Zhang, Jacobs, and Vorobeychik]{sarkar2024gomaa}
Anindya Sarkar, Srikumar Sastry, Aleksis Pirinen, Chongjie Zhang, Nathan Jacobs, and Yevgeniy Vorobeychik.
\newblock Gomaa-geo: Goal modality agnostic active geo-localization.
\newblock \emph{Advances in Neural Information Processing Systems}, 37:\penalty0 104934--104964, 2024.

\bibitem[Schulman et~al.(2017)Schulman, Wolski, Dhariwal, Radford, and Klimov]{schulman2017proximal}
John Schulman, Filip Wolski, Prafulla Dhariwal, Alec Radford, and Oleg Klimov.
\newblock Proximal policy optimization algorithms.
\newblock \emph{arXiv preprint arXiv:1707.06347}, 2017.

\bibitem[Schwarzer et~al.(2020)Schwarzer, Anand, Goel, Hjelm, Courville, and Bachman]{schwarzer2020data}
Max Schwarzer, Ankesh Anand, Rishab Goel, R~Devon Hjelm, Aaron Courville, and Philip Bachman.
\newblock Data-efficient reinforcement learning with self-predictive representations.
\newblock \emph{arXiv preprint arXiv:2007.05929}, 2020.

\bibitem[Shao et~al.(2024)Shao, Wang, Zhu, Xu, Song, Bi, Zhang, Zhang, Li, Wu, et~al.]{shao2024deepseekmath}
Zhihong Shao, Peiyi Wang, Qihao Zhu, Runxin Xu, Junxiao Song, Xiao Bi, Haowei Zhang, Mingchuan Zhang, YK~Li, Yang Wu, et~al.
\newblock Deepseekmath: Pushing the limits of mathematical reasoning in open language models.
\newblock \emph{arXiv preprint arXiv:2402.03300}, 2024.

\bibitem[Sim{\'e}oni et~al.(2025)Sim{\'e}oni, Vo, Seitzer, Baldassarre, Oquab, Jose, Khalidov, Szafraniec, Yi, Ramamonjisoa, et~al.]{simeoni2025dinov3}
Oriane Sim{\'e}oni, Huy~V Vo, Maximilian Seitzer, Federico Baldassarre, Maxime Oquab, Cijo Jose, Vasil Khalidov, Marc Szafraniec, Seungeun Yi, Micha{\"e}l Ramamonjisoa, et~al.
\newblock Dinov3.
\newblock \emph{arXiv preprint arXiv:2508.10104}, 2025.

\bibitem[Sun et~al.(2026)Sun, Sun, Huang, and Knoll]{sun2026omega}
Zhenguo Sun, Yu~Sun, Hande Huang, and Alois Knoll.
\newblock {$\omega$}-eva: Envision, verify, and act with latent interactive world models.
\newblock \emph{arXiv preprint arXiv:2606.09457}, 2026.

\bibitem[Wang et~al.(2025)Wang, Zhang, Wang, Gao, Li, Wang, Chen, Wan, Lu, Yang, Wang, Krishna, Wu, Fei-Fei, Choi, and Li]{wang2025vagen}
Kangrui Wang, Pingyue Zhang, Zihan Wang, Yaning Gao, Linjie Li, Qineng Wang, Hanyang Chen, Chi Wan, Yiping Lu, Zhengyuan Yang, Lijuan Wang, Ranjay Krishna, Jiajun Wu, Li~Fei-Fei, Yejin Choi, and Manling Li.
\newblock Vagen: Reinforcing world model reasoning for multi-turn vlm agents.
\newblock In \emph{The Thirty-ninth Annual Conference on Neural Information Processing Systems}, 2025.
\newblock URL \url{https://vagen-ai.github.io/}.

\bibitem[Wang et~al.(2026)Wang, Li, Peng, Si, Wang, Sun, and Li]{wang2026envrl}
Zhitong Wang, Songze Li, Hao Peng, Shuzheng Si, Yi~Wang, Maosong Sun, and Juanzi Li.
\newblock Envrl: Learn from environment dynamics in agentic reinforcement learning.
\newblock \emph{arXiv preprint arXiv:2606.17680}, 2026.

\bibitem[Wu et~al.(2025)Wu, Tian, Swamy, and Bajcsy]{wu2025foresight}
Yilin Wu, Ran Tian, Gokul Swamy, and Andrea Bajcsy.
\newblock From foresight to forethought: Vlm-in-the-loop policy steering via latent alignment.
\newblock \emph{arXiv preprint arXiv:2502.01828}, 2025.

\bibitem[Xiao et~al.(2025)Xiao, Sun, Shao, Gan, Liu, Wu, Guan, and Deng]{xiao2025uav}
Jianqiang Xiao, Yuexuan Sun, Yixin Shao, Boxi Gan, Rongqiang Liu, Yanjin Wu, Weili Guan, and Xiang Deng.
\newblock Uav-on: A benchmark for open-world object goal navigation with aerial agents.
\newblock In \emph{Proceedings of the 33rd ACM International Conference on Multimedia}, pp.\  13023--13029, 2025.

\bibitem[Zhang et~al.(2026{\natexlab{a}})Zhang, Gong, Hao, Fu, Zhang, Zhou, Ye, Liang, Liang, and Ding]{zhang2026futurenav}
Lingfeng Zhang, Zeying Gong, Xiaoshuai Hao, Haoxiang Fu, Qiang Zhang, Mingliang Zhou, Hangjun Ye, Xiaojun Liang, Junwei Liang, and Wenbo Ding.
\newblock Futurenav: Unified world-action modeling for vision-and-language navigation.
\newblock \emph{arXiv preprint arXiv:2606.30367}, 2026{\natexlab{a}}.

\bibitem[Zhang et~al.(2026{\natexlab{b}})Zhang, Wu, Xu, Luo, Zhi, Huang, Ren, Liu, and Zhang]{zhang2026world2vlm}
Wanyue Zhang, Wenxiang Wu, Wang Xu, Jiaxin Luo, Helu Zhi, Yibin Huang, Shuo Ren, Zitao Liu, and Jiajun Zhang.
\newblock World2vlm: Distilling world model imagination into vlms for dynamic spatial reasoning.
\newblock \emph{arXiv preprint arXiv:2604.26934}, 2026{\natexlab{b}}.

\bibitem[Zhao et~al.(2026)Zhao, Xu, Feng, Zhang, Wang, Wang, Ji, Wang, Fang, Zheng, et~al.]{zhao2026worldvln}
Baining Zhao, Jiacheng Xu, Weicheng Feng, Xin Zhang, Zhaolu Wang, Haoyang Wang, Shilong Ji, Ziyou Wang, Jianjie Fang, Zhiheng Zheng, et~al.
\newblock Worldvln: Autoregressive world action model for aerial vision-language navigation.
\newblock \emph{arXiv preprint arXiv:2605.15964}, 2026.

\bibitem[Zhou et~al.(2025)Zhou, Pan, LeCun, and Pinto]{zhou2025dino}
Gaoyue Zhou, Hengkai Pan, Yann LeCun, and Lerrel Pinto.
\newblock Dino-wm: world models on pre-trained visual features enable zero-shot planning.
\newblock In \emph{Proceedings of the 42nd International Conference on Machine Learning}, pp.\  79115--79135, 2025.

\bibitem[Zhu et~al.(2026)Zhu, Lin, Long, Cao, Wang, Pang, and Liu]{zhu2026thinking}
Chenming Zhu, Jingli Lin, Yilin Long, Peizhou Cao, Tai Wang, Jiangmiao Pang, and Xihui Liu.
\newblock Thinking with imagination: Agentic visual spatial reasoning with world simulators.
\newblock \emph{arXiv preprint arXiv:2606.06476}, 2026.

\end{thebibliography}
